\documentclass{article}
\usepackage{preprint,times}

\usepackage{amsmath,amsfonts,bm}

\usepackage[hyphens]{url}
\usepackage{graphicx}
\usepackage{float}
\usepackage{placeins}
\usepackage{afterpage}
\usepackage{wrapfig}
\usepackage{needspace}
\usepackage{amssymb}
\usepackage{booktabs}
\usepackage{titletoc}
\usepackage{multirow}
\usepackage{tabularx}
\usepackage{array}
\usepackage{makecell}
\usepackage[most]{tcolorbox}
\usepackage{listings}
\newcolumntype{C}[1]{>{\centering\arraybackslash}p{#1}}
\usepackage{colortbl}
\usepackage{hyperref}
\definecolor{citeblue}{rgb}{0,0,0.5}
\definecolor{pagenavy}{RGB}{0,0,139}
\hypersetup{colorlinks=true,linkcolor=black,urlcolor=black,filecolor=black,citecolor=citeblue}
\usepackage{doi}
\usepackage{fontawesome5}

\definecolor{avgblue}{RGB}{235,243,250}
\definecolor{checkgreen}{RGB}{0,170,0}
\definecolor{crossred}{RGB}{220,0,0}
\newcommand{\cmark}{\textcolor{checkgreen}{\checkmark}}
\newcommand{\xmark}{\textcolor{crossred}{$\times$}}

\definecolor{leankeyword}{RGB}{120,45,145}
\definecolor{leancomment}{RGB}{55,125,70}
\definecolor{leanstring}{RGB}{165,75,25}
\lstdefinelanguage{lean}{
  morekeywords={theorem,lemma,def,noncomputable,private,namespace,end,open,
    import,variable,section,where,by,let,have,show,from,fun,if,then,else,
    match,with,do,exact,apply,refine,intro,rw,simp,simpa,calc,constructor},
  sensitive=true,
  morecomment=[l]{--},
  morecomment=[s]{/-}{-/},
  morestring=[b]"
}
\lstdefinestyle{lean}{
  language=lean,
  frame=single,
  breaklines=true,
  breakatwhitespace=false,
  breakindent=0pt,
  columns=fullflexible,
  keepspaces=true,
  showstringspaces=false,
  basicstyle=\ttfamily\small,
  keywordstyle=\color{leankeyword}\bfseries,
  commentstyle=\color{leancomment},
  stringstyle=\color{leanstring}
}

\title{MLP-Bench:\\ Towards End-to-End Formal Research\\ Assistance in Machine Learning Theory}

\author{Yaowenqi Liu\thanks{Co-first authors.}\;, Ruida Wang\footnotemark[1]\;,
Rui Pan\footnotemark[1]\;, Yuxing Liu, Yifan Hao, Tong Zhang \\
University of Illinois Urbana-Champaign \\
\texttt{\{yl140,ruidaw,ruip4,yuxing6,yifanh12,tozhang\}@illinois.edu} \\[0.6em]
\faGithub\ \href{https://github.com/HowardLiu0830/MLP-Bench}{Code} \quad
\href{https://huggingface.co/datasets/Madao0830/MLP-Bench}{%
  \raisebox{-0.15em}{\includegraphics[height=1.1em]{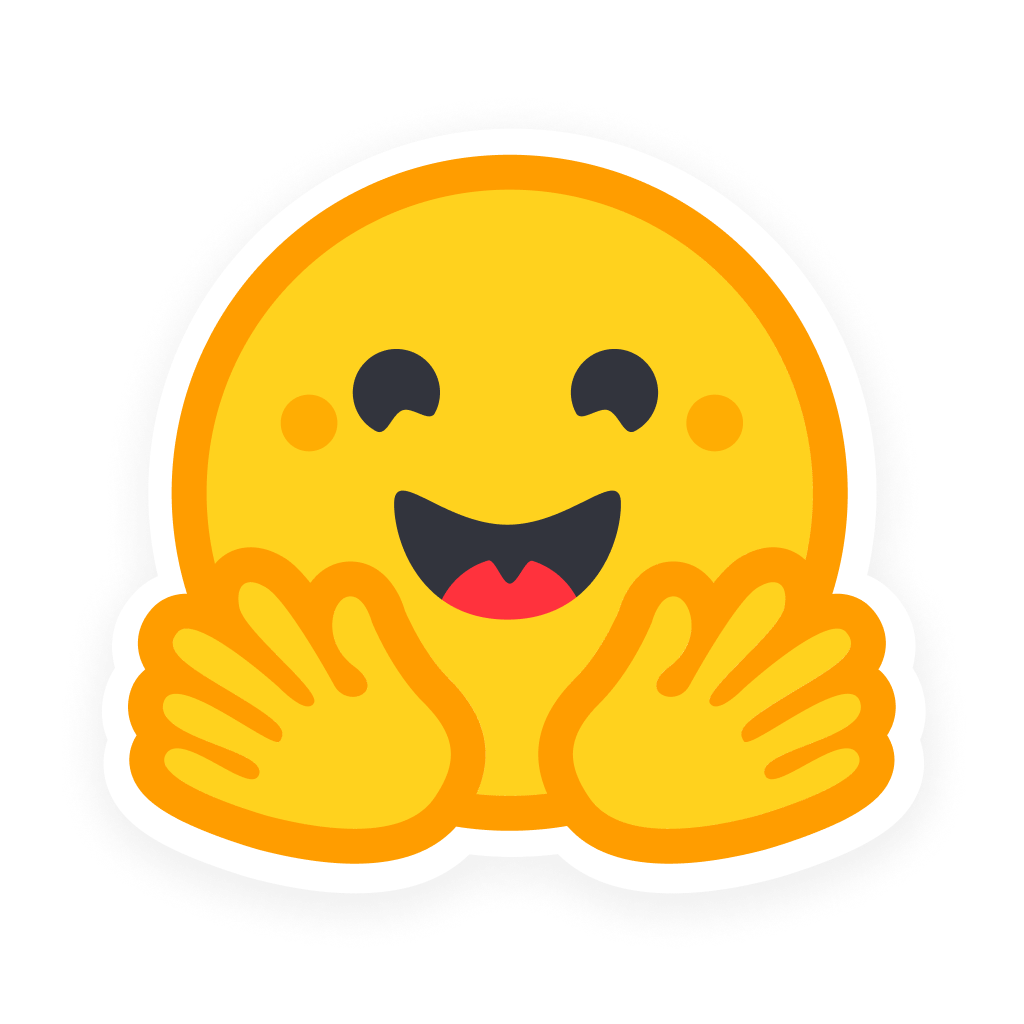}}\ Dataset} \quad
{\color{pagenavy}\faGlobe}\ \href{https://howardliu0830.github.io/MLP-Bench/}{Project Page}
}

\begin{document}
\raggedbottom

\maketitle
\enlargethispage{2\baselineskip}

\begin{abstract}
Large language models (LLMs) have demonstrated strong mathematical reasoning and autonomous research abilities, yet whether they can assist the rigorous construction and verification of machine learning (ML) theory remains underexplored. Since ML theory rests on precise assumptions and derivations, we ground our study in Lean, which mechanically checks every derivation against its stated assumptions. Mirroring how theory is actually developed and refereed, we frame formal ML theory research as two complementary capabilities: \emph{forward construction}, which assists theory derivation, and \emph{backward verification}, which assists reviewing. We instantiate this framework in the \textbf{M}achine Learning \textbf{L}ean \textbf{P}roof Benchmark (\textbf{MLP-Bench}), a 360-problem benchmark spanning 16 topics. \emph{Forward construction} is realized by two tasks, formalizing natural-language (NL) theorems into Lean statements and proving given Lean statements. \emph{Backward verification} is realized by a third task, judging whether a proof is correct and, if not, localizing the first erroneous step with Lean-checked evidence. Evaluating 11 models, \emph{forward construction} remains challenging. Auto-formalization reaches at most a \textbf{27.5\%} bidirectional equivalence (BEq) pass rate against gold Lean statements, with omitted implicit assumptions a major failure mode, and specialized provers solve \textbf{0.0\%} of theorem-proving problems. In \emph{backward verification}, models localize errors more reliably by constructing Lean-checked refutation than by attempting to prove each step. To our knowledge, MLP-Bench is the first Lean benchmark for end-to-end LLM assistance in ML theory research.
\end{abstract}

\section{Introduction}

\afterpage{%
  \begin{table}[t]
    \centering
    \setlength{\abovecaptionskip}{0pt}
    \setlength{\belowcaptionskip}{3pt}
    \caption{Comparison with representative proof-reasoning benchmarks.
    \cmark{} marks an explicitly targeted capability; ``research-level'' denotes
    realistic research or graduate-level material.}
    \label{tab:benchmark-comparison}
    \setlength{\tabcolsep}{5pt}
    \renewcommand{\arraystretch}{1.0}
    \resizebox{\textwidth}{!}{%
    \begin{tabular}{@{}l l c c c c c@{}}
      \toprule
      Benchmark & Source &
      \makecell{Auto-\\formalization} &
      \makecell{Theorem-\\proving} &
      \makecell{Proof-\\verification} &
      \makecell{Research-\\level} &
      \makecell{ML\\theory} \\
      \midrule
      ProofNet~\citep{azerbayev2023proofnet}
        & Textbooks
        & \cmark & \cmark & \xmark & \xmark & \xmark \\
      LeanDojo~\citep{yang2023leandojo}
        & Formal libraries
        & \xmark & \cmark & \xmark & \xmark & \xmark \\
      PutnamBench~\citep{tsoukalas2024putnambench}
        & Competition
        & \xmark & \cmark & \xmark & \xmark & \xmark \\
      RLM25~\citep{poiroux2025reliable}
        & Research projects
        & \cmark & \xmark & \xmark & \cmark & \xmark \\
      FormalMATH~\citep{yu2025formalmath}
        & Mixed exercises
        & \xmark & \cmark & \xmark & \xmark & \xmark \\
      FormalML~\citep{yang2025formalml}
        & Formal libraries
        & \xmark & \cmark & \xmark & \xmark & \cmark \\
      ProcessBench~\citep{zheng2025processbench}
        & Math solutions
        & \xmark & \xmark & \cmark & \xmark & \xmark \\
      Hard2Verify~\citep{pandit2025hard2verify}
        & Competition math
        & \xmark & \xmark & \cmark & \xmark & \xmark \\
      ArxivMathGradingBench~\citep{barkallah2026pseudoformal}
        & Research papers
        & \xmark & \xmark & \cmark & \cmark & \xmark \\
      \midrule
      \rowcolor{avgblue}
      \textbf{MLP-Bench (ours)}
        & \makecell[l]{\textbf{Research papers, textbooks,}\\\textbf{graduate lectures}}
        & \cmark & \cmark & \cmark & \cmark & \cmark \\
      \bottomrule
    \end{tabular}%
    }
    \vspace{-8pt}
  \end{table}%
  \FloatBarrier
  \afterpage{%
\begin{figure}[t]
    \centering
    \includegraphics[width=\linewidth]{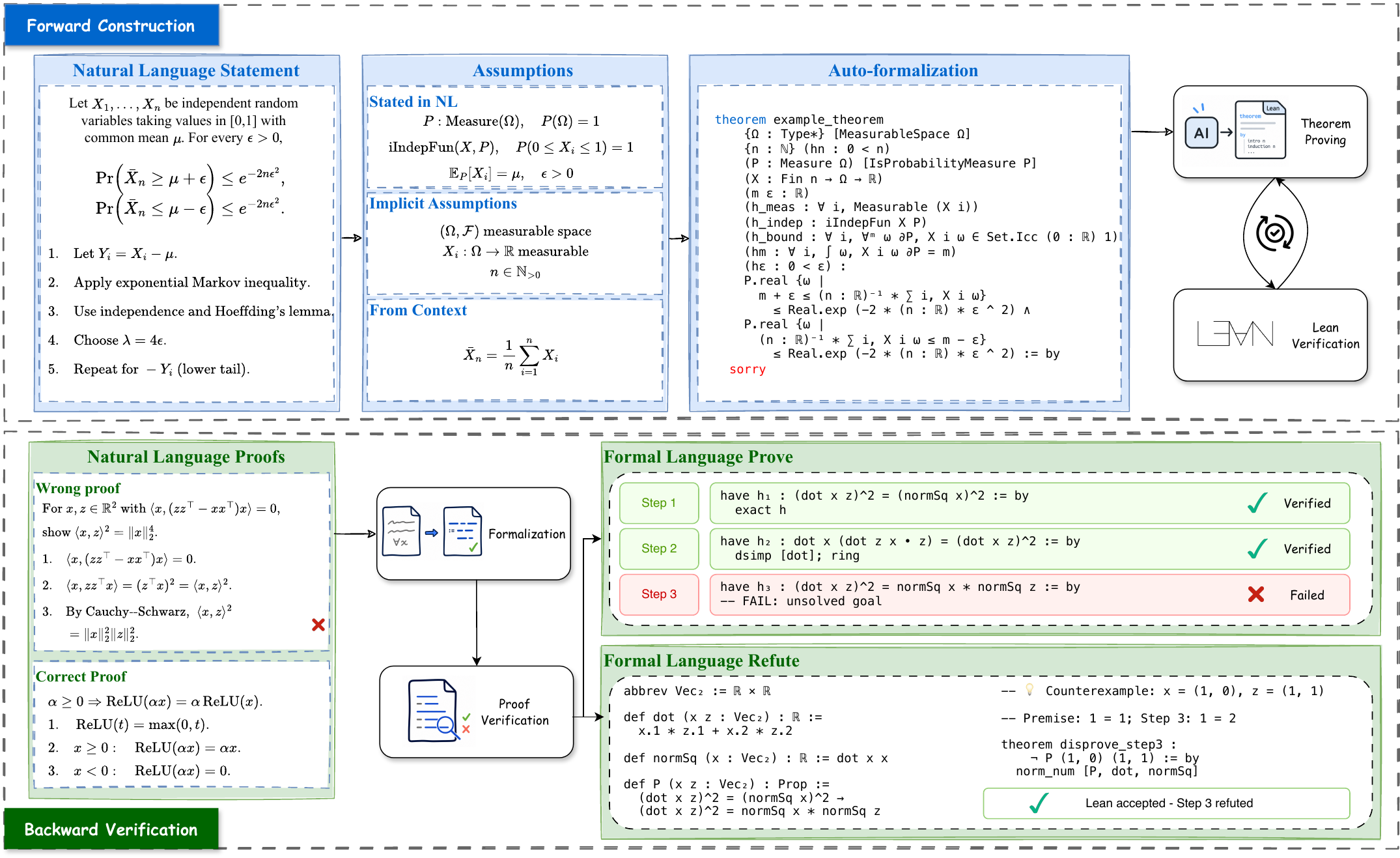}
    \caption{\textbf{MLP-Bench forward-backward framework:} \emph{Forward construction} (top)
    covers auto-formalization and theorem-proving. \emph{Backward verification} (bottom) covers
    proof verification, localizing the first erroneous step with Lean-checked evidence. Check
    Section~\ref{sec:benchmark-construction} for further details.}
    \label{fig:example}
    \vspace{-1\baselineskip}
\end{figure}
  }%
}

Large language model (LLM) agents have been widely used for assisting scientific research. Idea-generation agents propose hypotheses and identify promising research directions~\citep{lu2024aiscientist}. These ideas can then be implemented by coding agents, which run experiments, debug them, and inspect the results~\citep{huang2024mlagentbench,schmidgall2025agentlaboratory}. At the other end of the pipeline sit review agents, which rely on the surrounding literature to assess a paper along multiple dimensions~\citep{liu2025guide,zhu2025deepreview}. However, these efforts largely center on empirical research, and whether LLMs can assist in rigorously constructing and verifying theoretical results remains unclear. The gap matters because the two kinds of claims are checked differently: an empirical claim can be re-checked by rerunning an experiment, whereas a theoretical claim is trustworthy only when every assumption holds and every logical step is sound. Although LLMs show strong mathematical reasoning, they still produce subtle logical errors and struggle to repair them without external feedback~\citep{lewkowycz2022minerva,huang2024selfcorrect}. Assessing whether LLM agents can rigorously assist theoretical ML research end-to-end, from constructing theorems to verifying them, is therefore an important but unaddressed problem.

Lean 4~\citep{demoura2021lean4} offers a rigorous testbed for this problem. Its kernel checks
every assumption and step, and its Mathlib library~\citep{mathlib2020} supplies a broad base of
formalized mathematics to build on. Recent frontier models have used it to formalize a claimed
resolution of the Navier--Stokes Millennium Prize Problem~\citep{openai2026navierstokes}
and an existing proof of Fermat's Last Theorem~\citep{anthropic2026flt},
underscoring its growing role in assisting verifiable theoretical research.
However, existing Lean benchmarks largely target competition problems, textbook
exercises, or goals drawn from formal libraries~\citep{zheng2021minif2f,
azerbayev2023proofnet, yang2023leandojo, tsoukalas2024putnambench}. FormalML
moves toward ML theory but evaluates subgoal completion inside an existing
Lean skeleton~\citep{yang2025formalml}. Table~\ref{tab:benchmark-comparison} shows that no
prior benchmark jointly covers auto-formalization, theorem-proving, and proof-verification for research-level ML theory. This gap matters, because research-level ML theory requires models to
recover assumptions left implicit in papers when formalizing claims,
construct long, multi-step proofs from scratch under Lean feedback, and
scrutinize the logical rigor of proof steps. We therefore ask: \emph{are today's LLM agents ready to assist theoretical ML
research end-to-end under formal verification?}

To answer this question, we introduce \textbf{MLP-Bench} (\textbf{M}achine Learning
\textbf{L}ean \textbf{P}roof \textbf{Bench}mark), which evaluates
LLM agents on the complementary capabilities of \emph{forward construction}
and \emph{backward verification} for theoretical ML in Lean, spanning three
tasks. The \emph{forward} mode covers two tasks: auto-formalization and
theorem-proving. In auto-formalization, a model is given an informal theorem
and its surrounding context and must faithfully translate the theorem
into a Lean statement; in theorem-proving, a
model is given a human-verified Lean statement and required to construct a complete
proof. The \emph{backward} mode covers proof verification. Each instance
presents 3--5 consecutive theorems from a paper or textbook, each with a
multi-step proof, either fully correct or containing an error. A model must judge correctness
and, if incorrect, localize the first erroneous step with Lean-checked
evidence. Figure~\ref{fig:example} illustrates all three tasks with concrete
examples.

Evaluating models on MLP-Bench yields three key findings. First,
auto-formalization remains a major bottleneck: even the strongest model,
Claude-Opus-5, reaches only a \textbf{27.5\%} BEq pass rate against gold Lean
statements, with a major failure mode arising because ML theorems leave
assumptions such as integrability or measurability implicit, and models
struggle to recognize them and write them explicitly in Lean. Second,
specialized Lean provers score \textbf{0.0\%} on our theorem-proving task
and remain markedly weaker on individual, decomposed proof steps,
suggesting that pure-mathematics training
data does not generalize to ML theory. Third, in \emph{backward verification}, requiring a Lean-checked refutation
to reject a step localizes errors far more reliably than rejecting on proof
failure, suggesting that models are better at finding counterexamples than at
proving steps.

Our contributions are summarized as follows:

\begin{itemize}
    \item We propose a \textbf{forward--backward} framework for evaluating end-to-end LLM
    assistance in theoretical ML research under formal verification, and
    instantiate it as \textbf{MLP-Bench}, spanning auto-formalization,
    theorem-proving, and proof-verification.

    \item Our benchmark innovates by focusing on graduate- and research-level ML theory,
    whose theorems leave assumptions implicit and whose proofs are substantially longer and harder than those of the competition-level problems prior Lean benchmarks emphasize.

    \item We identify implicit-assumption recovery as a bottleneck in
    \emph{forward construction} and show that complete theorem-proving benefits
    substantially from the agentic setting. For \emph{backward verification},
    requiring Lean-checked refutations yields more reliable error localization
    than flagging steps on proof failure.
\end{itemize}

More broadly, \textbf{MLP-Bench} offers a testbed for tracking whether agentic systems
can move beyond empirical experimentation to construct and scrutinize
theoretical claims rigorously. Its findings point toward
directions for future work, from closing the assumption-recovery gap in
auto-formalization to building practical verification tools on Lean-checked
refutation.

\section{MLP-Bench}
\label{sec:benchmark-construction}

To assess how well LLM agents can assist theoretical ML research,
we introduce \textbf{MLP-Bench}, comprising 360 problems across 16 topics.
It evaluates \emph{forward construction} and \emph{backward verification}
in Lean through auto-formalization, theorem-proving, and proof-verification.
In this section, we describe the design and construction of the three tasks in detail.

\subsection{Benchmark Construction}

\subsubsection{Data Collection \& Processing}

For \emph{forward construction}, we draw graduate-level tasks from graduate
instructional materials and research-level tasks from
\emph{Journal of Machine Learning Research} (JMLR) papers published between
2002 and 2026. For proof verification, each problem consists of three to
five ordered theorems with their NL proofs. Fully correct
groups are taken from textbooks, graduate lecture notes, and JMLR papers,
while real flawed cases
are recovered from ICLR submissions and public peer reviews from 2017
through 2025~\citep{iclropenreview}. In addition to these real flawed cases,
we construct synthetic cases by introducing a localized error into a
verified proof, such as weakening an assumption or reversing an inequality;
to ensure diverse error types, LLMs generate a large pool of candidate errors under rubrics, from which the authors select representative ones. The distribution over real and synthetic flawed
cases is shown in Appendix~\ref{app:proof-verification-distribution}. The source collections are listed in
Appendix~\ref{app:proof-source-collections}. We include source materials only when
their licenses permit open release of the derived benchmark data or their
authors have granted permission for such release. We convert each source PDF to
Markdown using MinerU~\citep{wang2024mineru} and then use GPT-5.5 to extract necessary context. 

\subsubsection{Formalization \& Validation}

For \emph{forward-construction} tasks, the authors first outline each formalization, and an LLM agent fills in the Lean statement. The agent strictly follows this outline, writing out in Lean the implicit assumptions and notation expansions the authors identified. Candidates undergo
manual semantic faithfulness checks and Lean
compilation, with failures revised by the authors using compiler and proof-state feedback.
Proofs are then constructed through a human-in-the-loop process that follows the original NL proof, with reviewers continually checking faithfulness and correcting statement issues until complete Lean-checked proofs are obtained.
All 120 Lean statements have gold proofs aligned with their original
NL proofs. For
theorem-proving instances, we remove the target Lean proof while retaining
the NL statement as context.

For proof-verification, error locations are recorded when synthetic
errors are introduced or when cases are curated from flaws identified in
peer reviews. Human reviewers verify that, within each flawed group of
theorem--proof pairs, the labeled step is the first \emph{substantive
error}, with all preceding steps valid. A substantive error is a false
claim or an invalid proof step under the stated assumptions, even if the
theorem's conclusion remains true. Minor issues commonly tolerated in ML
theory (e.g., trivially valid boundary cases or loose but valid bounds) do
not count; see Appendix~\ref{app:proof-verification-error-criteria} for
detailed criteria. For groups labeled as correct, reviewers check every
theorem and proof to confirm that no substantive error is present.
Reviewer qualifications are given in
Appendix~\ref{app:annotator-reviewer-qualifications}.

\vspace{-0.5\baselineskip}
\subsubsection{Benchmark Statistics}
\vspace{-0.5\baselineskip}

\noindent
\begin{minipage}[t]{0.54\textwidth}
\vspace{0pt}
MLP-Bench contains 120 theorem instances for \emph{forward construction},
each yielding one auto-formalization problem and one theorem-proving
problem, for a total of 240 problems. Each theorem instance includes the
original NL theorem, context, and proof, along with a verified Lean
statement and its gold proof.
120 \emph{backward-verification} problems each present three to five ordered
theorems with their NL proofs, with 60 problems containing a
substantive error, while the remaining 60 are fully correct. Together,
these form 360 problems over 240 instances (120 theorems and 120
verification groups) across 16 topics; Figure~\ref{fig:topic-coverage} shows
their topic distribution.
\end{minipage}\hfill
\begin{minipage}[t]{0.44\textwidth}
\vspace{-2.0\baselineskip}
\setlength{\intextsep}{0pt}
\begin{figure}[H]
    \centering
    \includegraphics[width=\linewidth,trim=30 31 30 30,clip]{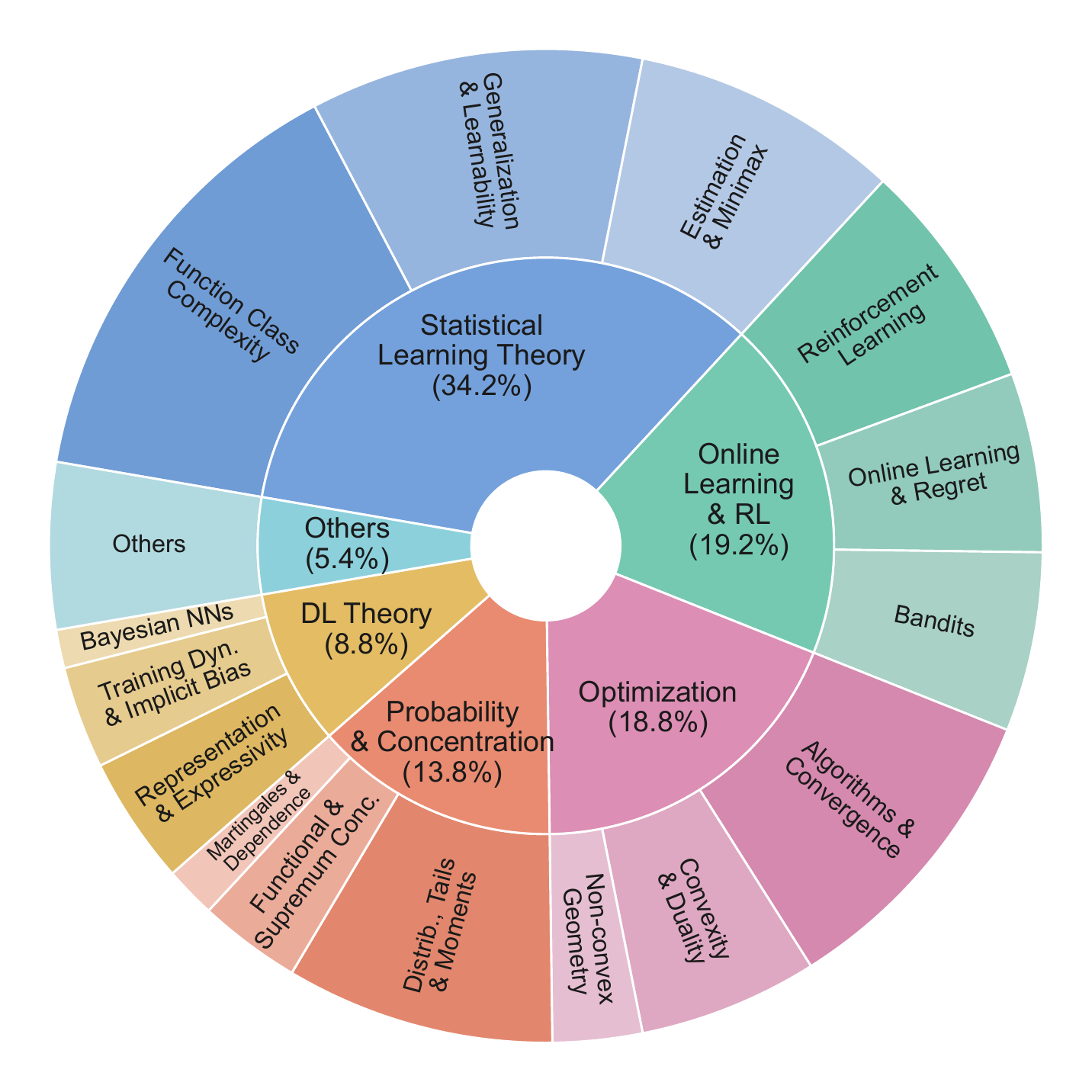}
    \vspace{-1.6\baselineskip}
    \caption{Topic distribution of MLP-Bench.}
    \label{fig:topic-coverage}
\end{figure}
\end{minipage}
\par
\vspace{-1.4\baselineskip}
\subsection{Task Description}
\vspace{-1ex}
In this section, we describe the \emph{forward-construction} and \emph{backward-verification}
tasks. Case studies and prompts are provided in Appendices~\ref{app:case-studies} and~\ref{app:prompts}, respectively.
\vspace{-1ex}
\subsubsection{Forward Construction}
\vspace{-1ex}

\paragraph{Auto-formalization.}
Given a Lean 4 file with one target theorem's statement blanked out,
together with the NL source theorem and its context, the model must restore
the text between the theorem's name and \texttt{:=} while preserving the
intended mathematical meaning. The proof is fixed to \texttt{sorry},
isolating statement formalization from proving. We evaluate the generated
statement against its gold Lean statement with BEq~\citep{liu2025rethinking}, a faithfulness metric
that deems two statements equivalent when each can be rewritten into a form
definitionally equal to the other. For higher recall, we let two
strong agents derive each statement from the other, accepting equivalence only when Lean verifies both directions and
the derivations pass the gates of Appendix~\ref{app:beq-gates}. We also report a \emph{validity rate}: the
proportion of generated statements that compile and that neither agent
refutes. BEq inherits the high-precision design of the original metric, so
certified pairs can be trusted as faithful even if some true equivalences go
uncertified. Validity instead gives a loose upper bound with high recall,
since every faithful statement compiles and cannot be refuted.

\par\vspace{-1.5ex}
\paragraph{Theorem-proving.}
Given a Lean 4 file with a human-verified target statement and its proof
replaced by \texttt{sorry}, the model must supply a complete Lean proof
without changing the statement. Unlike auto-formalization, this task provides
the formal claim and evaluates only the ability to prove it. We report the
proportion of problems solved, counting a proof as successful only
when Lean accepts the completed proof without \texttt{sorry} or newly
introduced axioms.

\vspace{-1ex}
\subsubsection{Backward Verification}
\vspace{-1.5ex}
\paragraph{Proof-verification.}
Each problem presents 3--5 ordered theorems with NL proofs
pre-segmented into steps. The model must locate the first substantive
error, if any. We compare two formal language (FL) decision rules, both
requiring the model to formalize every step in Lean itself. This mirrors real-world
verification, where reviewers receive only NL proofs and no Lean
formalization is available. Inspired by
Safe~\citep{liu2025safe}, \emph{FL Prove} flags the first step the model
fails to prove, treating proof failure as a rejection signal.
\emph{FL Refute} instead flags a step only when Lean accepts the model's
refutation of the step's formalization. The prediction is the earliest flagged step, or no error
if none is flagged. FL Prove thus reports no error only when every step is proved,
whereas FL Refute reports no error as long as every step's formalization compiles and
no refutation is provided, even if proofs are left as \texttt{sorry}. A prediction is
correct only if it reports no error for a correct group or exactly matches
the first annotated error in a flawed one. We
report precision, recall, accuracy, and F1 with flawed theorem groups as the
positive class. A mislocated error counts as both a false positive and a
false negative. Non-compiling or malformed outputs are scored as incorrect.

\section{Experiments}
\label{sec:experiments}
\providecommand{\modelrule}{%
  \specialrule{0.4pt}{0pt}{0pt}%
}
\providecommand{\resultdelta}[2]{%
  #1\rlap{\,{\tiny\textcolor{checkgreen}{(#2)}}}%
}
\providecommand{\resultdeltazero}[2]{%
  #1\rlap{\,{\tiny (#2)}}%
}
\makeatletter
\setlength{\@fptop}{0pt}
\makeatother

\begingroup
\setlength{\intextsep}{6pt}
\begin{table}[!b]
\centering
\setlength{\abovecaptionskip}{0pt}
\setlength{\belowcaptionskip}{3pt}
\setcounter{table}{1}
\begin{minipage}[t]{0.49\textwidth}
\vspace{0pt}
\caption{\textbf{Auto-formalization} results on 120 theorems, reporting
bidirectional equivalence (BEq) and validity (Valid) rates (\%) under
CoT and Agent settings.}
\label{tab:autoformalization_results}
\fontsize{8}{9.5}\selectfont
\setlength{\tabcolsep}{1.5pt}
\renewcommand{\arraystretch}{1.15}
\begin{tabular*}{\linewidth}{@{\extracolsep{\fill}}l c c c c@{}}
\toprule
\multirow{2}{*}{\textbf{Model}}
& \multicolumn{2}{c}{\textbf{BEq} $\uparrow$}
& \multicolumn{2}{c}{\textbf{Valid} $\uparrow$} \\
\cmidrule(lr){2-3}\cmidrule(lr){4-5}
& \textbf{CoT} & \textbf{Agent} & \textbf{CoT} & \textbf{Agent} \\
\midrule
\multicolumn{5}{l}{\textbf{Closed-source Models}} \\
\midrule
GPT-5.6-Luna & 13.3 & 17.5
& 41.7 & 55.8 \\
GPT-5.6-Terra & 13.3 & 18.3
& 40.0 & 55.0 \\
GPT-5.6-Sol & \underline{20.8} & \underline{25.0}
& 49.2 & \underline{66.7} \\
Claude-Sonnet-5 & 15.0 & 17.5
& \underline{50.8} & 64.2 \\
Claude-Opus-5 & \textbf{23.3} & \textbf{27.5}
& \textbf{74.2} & \textbf{78.3} \\
\midrule
\multicolumn{5}{l}{\textbf{Open-source Models}} \\
\midrule
DeepSeek-V4 Flash & 10.0 & 15.0 & 38.3 & 45.8 \\
Gemma-4 26B-A4B & 0.0 & 0.0 & 17.5 & 20.0 \\
Qwen3.5-9B & 0.0 & 0.0 & 15.0 & 16.7 \\
\bottomrule
\end{tabular*}
\end{minipage}\hfill
\begin{minipage}[t]{0.49\textwidth}
\vspace{0pt}
\caption{\textbf{Theorem-proving} results on 60 graduate and 60 research-level
Lean statements, reporting Lean-verified proof success rates (\%) under
CoT and Agent settings.}
\label{tab:lean_main_results}
\fontsize{8}{9.5}\selectfont
\setlength{\tabcolsep}{1.5pt}
\renewcommand{\arraystretch}{1.15}
\begin{tabular*}{\linewidth}{@{\extracolsep{\fill}}l c c c c@{}}
\toprule
\multirow{2}{*}{\textbf{Model}}
& \multicolumn{2}{c}{\textbf{Graduate}}
& \multicolumn{2}{c}{\textbf{Research}} \\
\cmidrule(lr){2-3}\cmidrule(lr){4-5}
& \textbf{CoT} & \textbf{Agent} & \textbf{CoT} & \textbf{Agent} \\
\midrule
\multicolumn{5}{l}{\textbf{Closed-source Models}} \\
\midrule
GPT-5.6-Luna & 0.0 & 3.3 & 0.0 & 10.0 \\
GPT-5.6-Terra & 0.0 & 5.0 & 0.0 & 10.0 \\
GPT-5.6-Sol & \textbf{1.7} & \underline{48.3} & 0.0 & \textbf{41.7} \\
Claude-Sonnet-5 & 0.0 & 46.7 & 0.0 & 28.3 \\
Claude-Opus-5 & 0.0 & \textbf{68.3} & 0.0 & \underline{40.0} \\
\midrule
\multicolumn{5}{l}{\textbf{Open-source Models}} \\
\midrule
Kimina-Prover-Distill-8B & 0.0 & 0.0 & 0.0 & 0.0 \\
DeepSeek-Prover-V2-7B & 0.0 & - & 0.0 & - \\
Goedel-Prover-V2-8B & 0.0 & 0.0 & 0.0 & 0.0 \\
\bottomrule
\end{tabular*}
\end{minipage}
\end{table}
\endgroup

\vspace{-0.75ex}
\subsection{Setup}
\vspace{-0.75ex}

We evaluate 11 open- and closed-source models under the task definitions
and metrics in Section~\ref{sec:benchmark-construction}, with results in
Tables~\ref{tab:autoformalization_results}, \ref{tab:lean_main_results},
and~\ref{tab:wrong_proof_results}.
Apart from general-purpose models, we include
DeepSeek-Prover-V2-7B~\citep{ren2025deepseekproverv2},
Goedel-Prover-V2-8B~\citep{lin2025goedelproverv2}, and
Kimina-Prover-Distill-8B~\citep{wang2025kiminaprover,kimina2025blog} as specialized Lean prover
baselines. For auto-formalization, GPT-5.6-Sol and Claude-Opus-5 serve as the two
evaluator agents that search for Lean equivalence proofs and refutations, each
run once per output, so no model is judged solely by itself. Since Lean
checks every proof, evaluator bias cannot inflate scores
(Appendix~\ref{app:beq-evaluator}). BEq accepts
equivalence verified by either evaluator, while validity requires
compilation and no refutation from either. Three gates reject
proofs that do not genuinely derive one statement from the other
(Appendix~\ref{app:beq-gates}).
For theorem-proving, we compare Chain-of-Thought (CoT)~\citep{wei2022cot} with
autonomous agents on 60 graduate and 60 research-level problems.
For proof-verification, we compare CoT and autonomous agents
under both \emph{FL Prove} and \emph{FL Refute} settings. For agent evaluations, we use Codex as the default
harness and Claude Code for Claude models, leveraging their native
integration. DeepSeek-Prover lacks
iterative refinement, so its agent results are marked ``--''; for Goedel-Prover
and Kimina-Prover, we use their official error-fixing workflows (Appendix~\ref{app:experiment-details}).

\vspace{-0.75ex}
\subsection{Main Results}
\vspace{-0.75ex}

Tables~\ref{tab:autoformalization_results} and~\ref{tab:lean_main_results}
report auto-formalization and theorem-proving results for \emph{forward
construction}, while Table~\ref{tab:wrong_proof_results} reports
proof-verification results for \emph{backward verification}.

\subsubsection{Forward Construction}
\vspace{-1ex}

\begingroup
\paragraph{Auto-formalization.}
\leavevmode\clubpenalty=0
Faithfully translating natural-language theorems into Lean remains
challenging. Claude-Opus-5 achieves the highest agentic BEq score, but
only \textbf{27.5\%} of its statements are verified as equivalent to the
gold. GPT-5.6-Sol, another top-tier model, reaches 66.7\% validity,
so \textbf{33.3\%} of its statements fail to compile or are refuted.
Thus, leading models struggle to produce faithful and valid statements. Our agentic BEq also certifies far more true
equivalences than the symbolic BEq$^{+}$ metric
(Appendix~\ref{app:beq-evaluator}).
Section~\ref{sec:auto-formalization-analysis} traces most failures to
omitted assumptions.
\par\endgroup

\paragraph{Theorem-proving.}
Successful proof construction largely depends on agentic iteration and
repair. CoT achieves at most
\textbf{1.7\%} on graduate problems and \textbf{0.0\%} on research problems, whereas
agents reach 68.3\% and 41.7\%, respectively. Yet all three open-source
specialized provers score \textbf{0.0\%} on both splits. Appendix~\ref{app:prover-pass32} shows that this remains the same even when sampling is scaled up to pass@32. This shows how poorly current specialized provers transfer to ML theory. Section~\ref{sec:theorem-proving-analysis}
examines specialized provers' limitations and the challenges
of constructing long ML proofs.\\

\begingroup
\setlength{\intextsep}{6pt}
\begin{table}[!t]
\centering
\setlength{\abovecaptionskip}{0pt}
\setlength{\belowcaptionskip}{3pt}
\caption{\textbf{Proof-verification} results on 120 MLP-Bench problems, comparing
FL Prove and FL Refute under CoT and Agent settings using precision,
recall, accuracy, and F1 (\%); parentheses report Agent F1 gains in
percentage points from FL Prove to FL Refute.}
\label{tab:wrong_proof_results}
\begingroup
\fontsize{6.8}{7.8}\selectfont
\setlength{\tabcolsep}{1.5pt}
\renewcommand{\arraystretch}{1.10}
\resizebox{\textwidth}{!}{%
\begin{tabular}{>{\raggedright\arraybackslash}p{1.95cm}
                >{\raggedright\arraybackslash}p{1.15cm}
                *{4}{C{0.88cm}}
                @{\hspace{2pt}\vrule width 0.4pt\hspace{2pt}}
                *{2}{C{0.88cm}}
                C{1.10cm}
                >{\raggedleft\arraybackslash}p{0.70cm} @{\hspace{0.60cm}}}
\toprule
\multirow{2}{*}{\textbf{Model}} &
\multirow{2}{*}{\textbf{Method}} &
\multicolumn{2}{c}{\textbf{Precision} $\uparrow$} &
\multicolumn{2}{c}{\textbf{Recall} $\uparrow$} &
\multicolumn{2}{c}{\textbf{Accuracy} $\uparrow$} &
\multicolumn{2}{c}{\textbf{F1} $\uparrow$} \\
\cmidrule(lr){3-4}\cmidrule(lr){5-6}\cmidrule(lr){7-8}\cmidrule(lr){9-10}
& & \textbf{CoT} & \textbf{Agent}
& \textbf{CoT} & \textbf{Agent}
& \textbf{CoT} & \textbf{Agent}
& \textbf{CoT} & \textbf{Agent} \\
\midrule
\multicolumn{10}{l}{\textbf{Closed-source Models}} \\
\midrule
\multirow{2}{*}{GPT-5.6-Luna}
& FL Prove & 1.7 & 2.5 & 3.3 & 5.0 & 3.3 & 2.5 & 2.3 & 3.4 \\
& FL Refute & 9.1 & 15.3 & 11.7 & 21.7 & 13.3 & 19.2 & 10.2 & \resultdelta{17.9}{+14.5} \\
\modelrule
\multirow{2}{*}{GPT-5.6-Terra}
& FL Prove & 1.7 & 3.3 & 3.3 & 6.7 & 1.7 & 3.3 & 2.2 & 4.4 \\
& FL Refute & 21.2 & 27.0 & \underline{30.0} & 33.3 & 23.3 & 32.5 & \underline{24.8} & \resultdelta{29.9}{+25.5} \\
\modelrule
\multirow{2}{*}{GPT-5.6-Sol}
& FL Prove & 1.8 & 8.8 & 3.3 & 16.7 & 1.7 & 10.8 & 2.3 & 11.5 \\
& FL Refute & 19.1 & 30.9 & \underline{30.0} & \underline{50.0} & 20.8 & 39.2 & 23.4 & \resultdelta{38.2}{+26.7} \\
\modelrule
\multirow{2}{*}{Claude-Sonnet-5}
& FL Prove & 2.6 & 12.8 & 5.0 & 23.3 & 3.3 & 19.2 & 3.4 & 16.6 \\
& FL Refute & \underline{26.0} & \underline{46.0} & 21.7 & 38.3 & \underline{34.2} & \underline{55.0} & 23.6 & \resultdelta{\underline{41.8}}{+25.2} \\
\modelrule
\multirow{2}{*}{Claude-Opus-5}
& FL Prove & 8.0 & 20.4 & 11.7 & 31.7 & 21.7 & 35.8 & 9.5 & 24.8 \\
& FL Refute & \textbf{59.5} & \textbf{61.7} & \textbf{36.7} & \textbf{61.7} & \textbf{62.5} & \textbf{67.5} & \textbf{45.4} & \resultdelta{\textbf{61.7}}{+36.9} \\
\midrule
\multicolumn{10}{l}{\textbf{Open-source Models}} \\
\midrule
\multirow{2}{*}{DeepSeek-V4 Flash}
& FL Prove & 1.0 & 1.7 & 1.7 & 3.3 & 0.8 & 1.7 & 1.3 & 2.3 \\
& FL Refute & 0.0 & 8.3 & 0.0 & 5.0 & 18.3 & 25.0 & 0.0 & \resultdelta{6.2}{+3.9} \\
\modelrule
\multirow{2}{*}{Gemma-4 26B-A4B}
& FL Prove & 1.0 & 0.0 & 1.7 & 0.0 & 0.8 & 0.0 & 1.3 & 0.0 \\
& FL Refute & 0.0 & 0.0 & 0.0 & 0.0 & 0.0 & 0.8 & 0.0 & \resultdeltazero{0.0}{+0.0} \\
\modelrule
\multirow{2}{*}{Qwen3.5-9B}
& FL Prove & 0.0 & 0.0 & 0.0 & 0.0 & 0.0 & 0.0 & 0.0 & 0.0 \\
& FL Refute & 0.0 & 0.0 & 0.0 & 0.0 & 0.0 & 0.0 & 0.0 & \resultdeltazero{0.0}{+0.0} \\
\bottomrule
\end{tabular}
}
\par
\endgroup
\end{table}
\endgroup

\vspace{-2ex}
\subsubsection{Backward Verification}

\paragraph{Proof-verification.}
FL Refute consistently outperforms FL Prove across all five closed-source
models. In the Agent setting, switching
from FL Prove to FL Refute raises GPT-5.6-Luna's F1 from 3.4\% to 17.9\% and
Claude-Opus-5's from 24.8\% to 61.7\%. The advantage therefore holds across
models with different sizes. This suggests that a Lean-checked
refutation is a more reliable error signal than a failed proof attempt.
Section~\ref{sec:proof-verification-analysis} examines this advantage through
error-localization behavior and models' relative strengths in refuting
versus proving claims.
Appendix~\ref{app:faithfulness-details} analyzes formalization faithfulness,
and Appendix~\ref{app:nl-baseline} compares FL Refute with an agentic NL
baseline, where Lean refutation improves over NL for Claude models but not
GPT models.

\section{Experiment Analysis}
\vspace{-1ex}
\subsection{Forward Construction}
\vspace{-1ex}
\subsubsection{Auto-formalization}
\label{sec:auto-formalization-analysis}
We identify the omission of implicit assumptions as a central failure mode
of current models in auto-formalization. Recovering basic prerequisites such
as measurability and integrability is foundational, because correctly translating
the rest of a theorem cannot compensate for missing hypotheses needed for
its validity. We systematically examine how often models omit assumptions,
how retaining assumptions relates to semantic equivalence, and which types
they omit.

\paragraph{Assumption omission is a major problem.}
Table~\ref{tab:assumption-omission-rates} shows that, even among Lean statements
that compile, \textbf{65.0--83.8\%} are flagged as omitting at least one
assumption in the gold statement.

\Needspace{20\baselineskip}
\begin{wraptable}{r}{0.40\textwidth}
\vspace{\dimexpr-\intextsep-\baselineskip\relax}
\centering
\caption{Assumption omission rates and BEq with no flagged omissions
(\%). Parentheses show gains over overall Agent BEq in percentage points.}
\label{tab:assumption-omission-rates}
\fontsize{8}{9}\selectfont
\setlength{\tabcolsep}{3pt}
\renewcommand{\arraystretch}{1.15}
\resizebox{\linewidth}{!}{%
\begin{tabular}{@{}lrr@{}}
\toprule
\textbf{Model} & \makecell{\textbf{Omissions}\\\textbf{$\geq 1$ (\%)}}
& \makecell{\textbf{BEq (\%)}\\\textbf{No omissions}} \\
\midrule
GPT-5.6-Luna & 79.1 & 47.8\,{\tiny\textcolor{checkgreen}{(+30.3)}} \\
GPT-5.6-Terra & 79.5 & 43.5\,{\tiny\textcolor{checkgreen}{(+25.2)}} \\
GPT-5.6-Sol & 73.4 & 48.3\,{\tiny\textcolor{checkgreen}{(+23.3)}} \\
Claude-Sonnet-5 & 73.3 & 41.9\,{\tiny\textcolor{checkgreen}{(+24.4)}} \\
Claude-Opus-5 & 65.0 & 48.8\,{\tiny\textcolor{checkgreen}{(+21.3)}} \\
DeepSeek-V4 Flash & 83.8 & 50.0\,{\tiny\textcolor{checkgreen}{(+35.0)}} \\
Gemma-4 26B-A4B & 75.7 & 0.0\,{\tiny (+0.0)} \\
Qwen3.5-9B & 81.2 & 0.0\,{\tiny (+0.0)} \\
\bottomrule
\end{tabular}%
}
\vspace{-1.5\intextsep}
\end{wraptable}

To identify omissions, we ask GPT-6-Astra and Claude-Opus-5 to
independently list the gold assumptions missing from a compiled
prediction, treating assumptions restated in different notation as present. An assumption
counts as omitted when both judges flag it and as present when neither
does, and the authors adjudicate the cases where the two judges disagree.

\paragraph{Complete assumptions are associated with higher BEq.}
Table~\ref{tab:assumption-omission-rates} reports BEq on predictions with
no flagged omissions. For the five closed-source models, BEq on this subset
ranges from \textbf{41.9\%} to \textbf{48.8\%}, exceeding their overall
Agent BEq scores by \textbf{21.3} to \textbf{30.3} percentage points, which
suggests that complete assumptions are associated with more faithful
formalization. However, BEq stays no more than 50\% even in this subset, and both
Gemma and Qwen remain at zero. Recovering the necessary assumptions is thus
necessary but not sufficient, as models must also preserve the remaining
mathematical content of the statement.

\par
\WFclear

\Needspace{22\baselineskip}
\begin{wrapfigure}[14]{r}{0.50\textwidth}
\centering
\vspace{-1\baselineskip}
\setlength{\abovecaptionskip}{3pt}
\includegraphics[width=\linewidth]{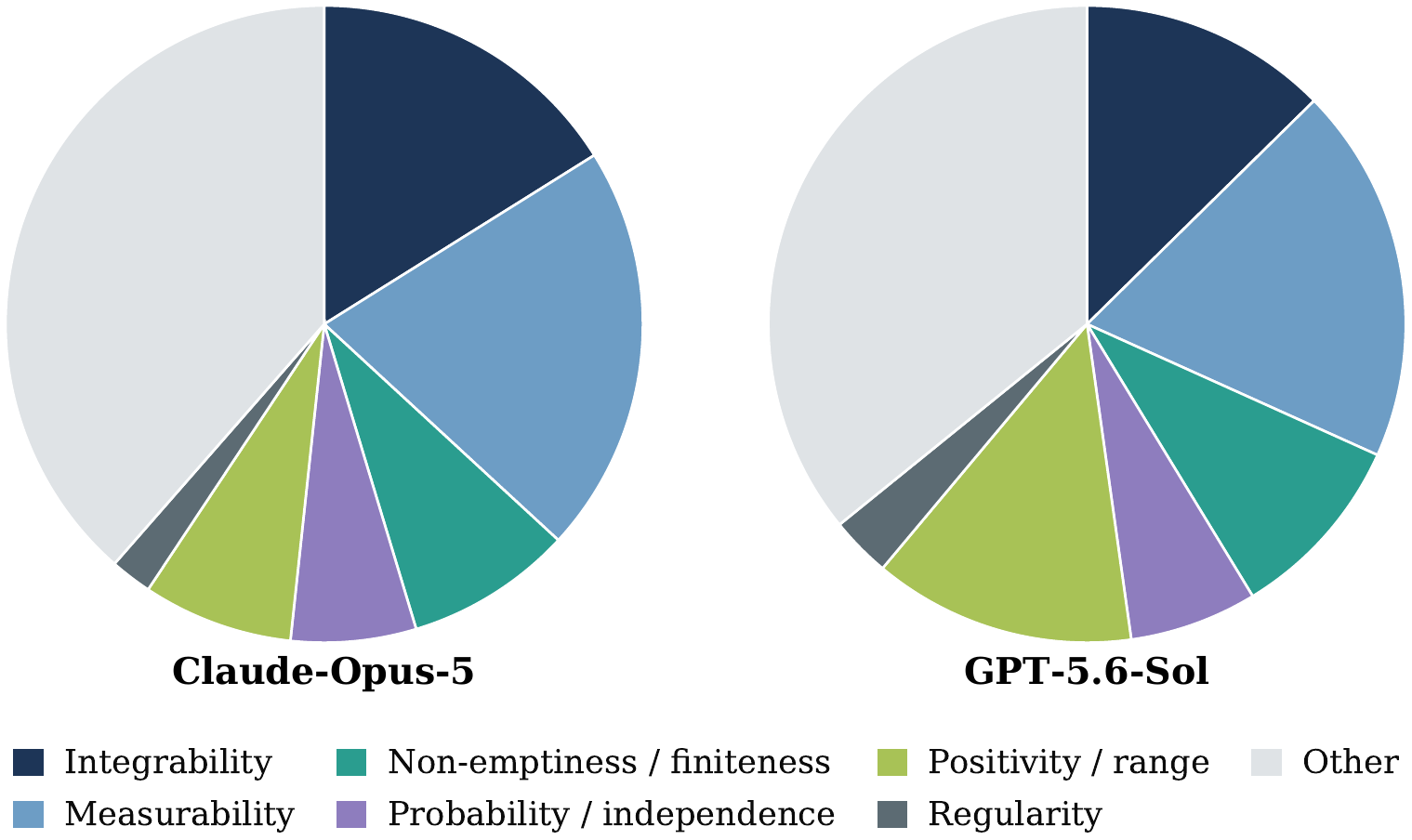}
\caption{Distribution of omitted assumptions by family for two leading
models.}
\label{fig:assumption-omission-families}
\end{wrapfigure}

\paragraph{Omissions span foundational conditions in ML theory.}
Figure~\ref{fig:assumption-omission-families} breaks down omitted
assumptions by family for Claude-Opus-5 and GPT-5.6-Sol. Measurability and
integrability account for substantial shares in both models, alongside
conditions on positivity, range, non-emptiness, probability, and
regularity. The large ``Other'' category indicates that omissions also
extend beyond these named families. The problem is therefore not confined
to one type of technical condition. Rather, models broadly struggle to make
explicit the prerequisites that support statements in ML theory.

Together, these analyses show that (1) models frequently omit basic
assumptions across many families of conditions, and (2) complete
assumptions are associated with higher BEq but do not guarantee faithful
formalization.
\par
\WFclear

\subsubsection{Theorem-proving}
\label{sec:theorem-proving-analysis}
In this subsection, we investigate why specialized theorem provers struggle with ML theory
problems. We first examine their ability to prove single steps, and then
how proof length compounds the difficulty of constructing graduate- and research-level ML proofs.

\paragraph{Single-step proving.}
We extract 150 non-trivial leaf subgoals from gold proofs, excluding
those closed by a single tactic, each with its local
context. Models attempt each subgoal once, without tools, compiler
feedback, or retries. Success requires compilation without
\texttt{sorryAx}.

Table~\ref{tab:per-step-proving} shows that specialized provers solve only
\textbf{12.7--18.7\%} of subgoals, compared with 52.0--84.7\%
for general-purpose models. Despite their strong performance on competition-level mathematics, which we confirm
on miniF2F (Appendix~\ref{app:minif2f}), specialized provers fail on most individual
ML theory subgoals even when given the local context. This suggests limited
generalization to ML theory, where probability, measure theory, and
integration play a central role. Specialized provers also perform poorly at ML proof subgoal decomposition
(Appendix~\ref{app:decomposition-quality}).

\begingroup\widowpenalty=0
\paragraph{Long proofs underscore the need for iterative refinement.}
Claude-Opus-5 performs best on single-step proving, achieving a success
rate of \textbf{84.7\%}. However, its CoT success rate on the whole-theorem
proving task is \textbf{0.0\%}. This contrast reflects the challenge of constructing complete proofs
\par\endgroup\vspace{-\parskip}
\begin{wraptable}[11]{r}{0.40\textwidth}
\vspace{\dimexpr0.75\baselineskip-\intextsep\relax}
\setlength{\abovecaptionskip}{0pt}
\setlength{\belowcaptionskip}{3pt}
\centering
\caption{Solve rates on 150 subgoals.}
\label{tab:per-step-proving}
\footnotesize
\setlength{\tabcolsep}{3pt}
\renewcommand{\arraystretch}{1.0}
\begin{tabular*}{\linewidth}{@{\extracolsep{\fill}}lr@{}}
\toprule
\textbf{Model} & \textbf{Solve rate (\%)} \\
\midrule
GPT-5.6-Luna & 52.0 \\
GPT-5.6-Terra & 60.7 \\
GPT-5.6-Sol & \underline{70.0} \\
Claude-Sonnet-5 & 64.0 \\
Claude-Opus-5 & \textbf{84.7} \\
Kimina-Prover-Distill-8B & 12.7 \\
DeepSeek-Prover-V2-7B & 18.7 \\
Goedel-Prover-V2-8B & 15.3 \\
\bottomrule
\end{tabular*}
\end{wraptable}

\noindent
for our graduate- and research-level problems, whose
gold proofs average \textbf{107} subgoals each. Solving these problems
requires correctly solving every subgoal, rather than
isolated ones. As errors compound over longer proofs,
whole-theorem success rates may decline \textbf{exponentially} with proof length.
Finding a correct decomposition adds further difficulty, helping explain
Claude-Opus-5's \textbf{0.0\%} whole-theorem CoT success despite strong
single-step performance.

Together with the gains from agentic proving, this gap underscores the
practical need for iterative refinement on graduate- and research-level
problems. Appendix~\ref{app:compile-errors} examines how models
reduce Lean compilation errors over successive revisions.

Together, these analyses highlight two findings:
(1) specialized provers fail to generalize effectively to graduate- and research-level ML theory, and
(2) iterative refinement is essential for tackling graduate- and
research-level problems in our benchmark.
\par
\WFclear

\subsection{Backward Verification}

\subsubsection{Proof-verification}
\label{sec:proof-verification-analysis}

We analyze proof-verification results, focusing on error-localization
behavior and on how models' ability to prove steps compares with their
ability to refute them.

\begin{wrapfigure}{r}{0.50\textwidth}
\vspace{\dimexpr0.5\baselineskip-\intextsep\relax}
\centering
\setlength{\abovecaptionskip}{3pt}
\includegraphics[width=\linewidth,trim=7 7 7 10,clip]{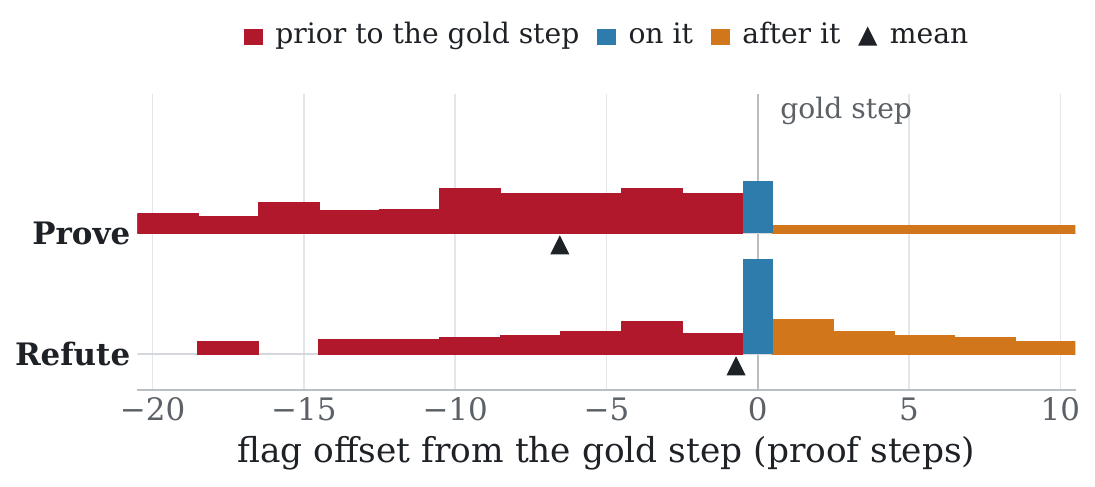}
\caption{Error-localization offsets on flagged flawed proofs in the Agent
setting, averaged across five models.}
\label{fig:refute-offset}
\end{wrapfigure}
\paragraph{FL Prove introduces an early-localization bias.}
Figure~\ref{fig:refute-offset} compares FL Prove and FL Refute in the
Agent setting, averaged across five models. Localization
offsets measure the difference between the reported and real error steps,
with negative values indicating earlier reports. For better visualization, bar heights use a square-root scale.
FL Prove predominantly reports steps before the first actual error. This
reflects a limitation of using proof failure as a rejection signal, as a
valid step may remain unproved because of limited proving capability. Since
the agent reports the earliest flagged step, such failures can preempt
the actual error and bias localization toward earlier steps. FL Refute
instead requires a Lean-checked refutation, shifting reports toward the
gold step and bringing the mean offset closer to zero. Thus, requiring
evidence of falsehood reduces the premature rejection induced by flagging
unproved steps, although both rules still make localization mistakes.
\par
\WFclear

\begin{wraptable}[12]{R}{0.40\textwidth}
\vspace{-\intextsep}
\centering
\caption{Proving vs.\ refutation success (\%); parentheses show gains
in percentage points.}
\label{tab:perturbed-refutation}
\small
\setlength{\tabcolsep}{3pt}
\renewcommand{\arraystretch}{1.15}
\begin{tabular*}{\linewidth}{@{\extracolsep{\fill}}lrr@{}}
\toprule
\textbf{Model} & \textbf{Prove} & \textbf{Refute} \\
\midrule
Claude-Opus-5 & 54.2 & \textbf{100.0}\,{\scriptsize\textcolor{checkgreen}{(+45.8)}} \\
GPT-5.6-Sol & 45.0 & 96.7\,{\scriptsize\textcolor{checkgreen}{(+51.7)}} \\
Claude-Sonnet-5 & 37.5 & 90.8\,{\scriptsize\textcolor{checkgreen}{(+53.3)}} \\
GPT-5.6-Terra & 7.5 & 75.0\,{\scriptsize\textcolor{checkgreen}{(+67.5)}} \\
GPT-5.6-Luna & 6.7 & 64.2\,{\scriptsize\textcolor{checkgreen}{(+57.5)}} \\
\bottomrule
\end{tabular*}
\vspace{-1.5\intextsep}
\end{wraptable}
\paragraph{Refuting is more tractable than proving.}
To examine counterexample construction separately from error localization,
we perturb each of the 120 benchmark Lean statements by modifying hypotheses,
conclusions, constants, quantifiers, or inequalities. Models
must prove the negated target without being told what changed.
Table~\ref{tab:perturbed-refutation} shows that refutation success exceeds
agent proving success in Table~\ref{tab:lean_main_results} by
\textbf{45.8} to \textbf{67.5} percentage points. Proving requires a coherent sequence
of valid deductions covering all cases allowed by the hypotheses, whereas
refuting a universal claim requires only one valid counterexample. Given a
false formal statement, refutation is thus the more tractable task for
current models, which helps explain why FL Refute outperforms FL Prove.

\paragraph{LLMs have limited understanding of ML theory.}
Our analysis of counterexample construction reveals a recurring cycle:
models \textit{localize a fault}, \textit{try special values}, and
iteratively refine their counterexamples using \textit{Lean feedback}. Models often rely on repeated
Lean-guided revisions rather than immediately identifying decisive
counterexamples; Appendix~\ref{app:counterexample-behaviour} provides the
detailed analysis and accuracy curves by compilation round.

These results reveal two findings. First, FL Refute outperforms FL Prove in
proof verification, largely benefiting from models' stronger performance on
refutation than on proving. Second, despite strong refutation performance,
models still exhibit limited ML-theoretic understanding, often finding
counterexamples through trial and error rather than directly identifying
the mathematical reason a claim fails.

\section{Related Work}
\label{sec:related-work}

\vspace{-0.5em}
\subsection{Auto-Formalization}

Auto-formalization translates an informal mathematical statement and its
context into a semantically faithful formal statement. Early work translated
competition problems into formal specifications, followed by ProofNet's
undergraduate benchmark~\citep{wu2022autoformalization,azerbayev2023proofnet}.
Lean Workbook and Herald build large-scale informal--formal parallel data~\citep{ying2024leanworkbook,gao2025herald}.
More recently, BEq and BEq+ evaluate semantic equivalence, with the latter also
introducing ProofNetVerif, ProofNet\#, and the research-level RLM25 benchmark~\citep{liu2025rethinking,poiroux2025reliable}. To our knowledge, no existing benchmark targets
ML theory, where faithful formalization requires recovering assumptions left
implicit in the source context.

\vspace{-0.5em}
\subsection{Theorem Proving}

Theorem proving takes a formal statement as input and must construct a complete
proof accepted by the Lean kernel. Beginning with miniF2F, benchmarks
expanded through FIMO, ProofNet, and LeanDojo~\citep{zheng2021minif2f,liu2023fimo,azerbayev2023proofnet,yang2023leandojo}.
PutnamBench raised difficulty and
FormalMATH broadened coverage~\citep{tsoukalas2024putnambench,yu2025formalmath}. FormalML enters ML theory but evaluates short
subgoals from existing formal libraries~\citep{yang2025formalml}. FATE pushes
toward research-level abstract algebra, where
specialized provers likewise collapse, but stays within pure
mathematics~\citep{jiang2026fate}.
To our knowledge, no existing benchmark requires complete, multi-step proofs for research-level
ML theorems.

\vspace{-0.5em}
\subsection{Proof Verification}

Proof verification determines whether a candidate argument is correct and,
when it is not, identifies the earliest invalid step. Outcome verifiers~\citep{cobbe2021verifiers} were
followed by step-level process supervision~\citep{lightman2023verify}, then by ProcessBench and
Hard2Verify for first-error localization~\citep{zheng2025processbench,pandit2025hard2verify}. Recent work evaluates
complete proofs, fine-grained grading, and pseudo-formal verification~\citep{dekoninck2025openproof,mahdavi2025generativeverifiers,
ma2026proofgrader,barkallah2026pseudoformal}. These methods focus on general
mathematics and rely mainly on learned or pseudo-formal judgments. To our
knowledge, no existing work grounds the verification of research-level ML
proofs in Lean-checked formalizations.

\section{Conclusion}

We introduced \textbf{MLP-Bench}, a benchmark for evaluating LLM agents on
\emph{forward construction} and \emph{backward verification} in theoretical
ML through auto-formalization, theorem-proving, and proof-verification in
Lean. Our results reveal an asymmetry in which current agents struggle to recover
implicit assumptions and construct complete proofs, yet readily refute
false Lean statements, which makes refutation a more reliable basis for
localizing errors. This suggests that their current promise lies more in
assisting critical scrutiny than in producing rigorous
theoretical results. Closing this gap requires advances in both faithful
formalization and research-level proving.
MLP-Bench provides a testbed for tracking these advances toward agents that
can reliably assist both the construction and verification of ML theory.

\bibliography{references}
\bibliographystyle{preprint}

\appendix
\clearpage
\startcontents[appendices]
\phantomsection
\pdfbookmark[1]{Appendix}{appendix-heading}
\section*{Appendix}
\printcontents[appendices]{}{1}{\setcounter{tocdepth}{2}}
\clearpage
\setlength{\intextsep}{6pt plus 2pt minus 2pt}

\section{Benchmark Details}
\label{app:proof-bench-sources}

\subsection{Source Collections and Data Contamination}
\label{app:proof-source-collections}

All source materials are used either under licenses that permit academic use
or with permission from the copyright holders. To the best of our knowledge, no theorem in our source collections has a publicly available Lean formalization or machine-checked proof.

For Proof-verification, prior exposure to NL content on OpenReview cannot be ruled out, but three
properties limit its effect. The sources contain no Lean code, so nothing
the FL rules require can be recalled. Public reviews point to a flaw by
page, equation, or line number rather than restating the proof, and our
problems carry none of these references, so a remembered comment does not
map to a step index. Finally, the model never renders the verdict itself,
and under FL Refute a flag still requires a counterexample that Lean accepts.

\begin{table}[H]
\centering
\caption{Source collections used to construct MLP-Bench.}
\label{tab:proof-bench-sources}
\small
\setlength{\tabcolsep}{5pt}
\renewcommand{\arraystretch}{1.15}
\begin{tabularx}{\linewidth}{l >{\raggedright\arraybackslash}X l}
\toprule
\textbf{Level} & \textbf{Source} & \textbf{Material} \\
\midrule
Graduate
& MIT 18.465, \emph{Statistical Learning Theory}~\citep{mit18465}
& Course notes \\
Graduate
& UC Berkeley EE227C, \emph{Convex Optimization and Approximation}~\citep{hardt2020ee227c}
& Course notes \\
Graduate
& Stanford CS229M/Stats 214, \emph{Machine Learning Theory}~\citep{stanfordcs229m}
& Course notes \\
Graduate
& \emph{Mathematical Analysis of Machine Learning Algorithms}~\citep{zhang2023mathematical}
& Textbook \\
Research
& \emph{Journal of Machine Learning Research} archive~\citep{jmlrarchive}
& Papers, 2002--2026 \\
Research
& ICLR OpenReview~\citep{iclropenreview}
& \makecell[l]{Submissions and public reviews,\\2017--2025} \\
\bottomrule
\end{tabularx}
\end{table}

\subsection{Proof-Verification Distribution}
\label{app:proof-verification-distribution}

\begin{figure}[H]
\centering
\includegraphics[width=0.62\linewidth]{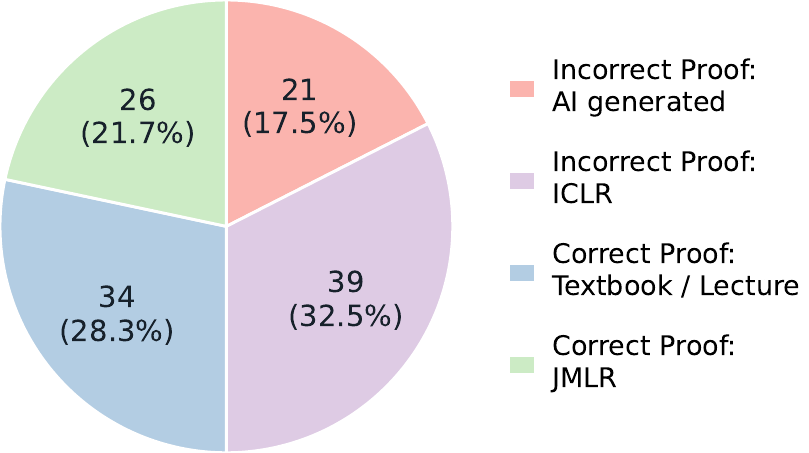}
\caption{\textbf{Distribution of proof-verification problems.} Counts and
percentages are shown by proof correctness and source category.}
\label{fig:proof-verification-distribution}
\end{figure}

The 120 proof-verification problems are balanced between incorrect and
correct proofs. Incorrect proofs comprise 21 synthetically generated cases
and 39 cases drawn from ICLR submissions and reviews, while correct proofs
comprise 34 cases from textbooks and graduate lecture notes and 26 cases from JMLR
papers (Figure~\ref{fig:proof-verification-distribution}).

\subsection{Annotator and Reviewer Qualifications}
\label{app:annotator-reviewer-qualifications}

The benchmark was constructed and reviewed by two PhD students and one
master's student in computer science. All have published at top-tier
ML conferences, and all are authors of this paper.

\section{Experiment Details}
\label{app:experiment-details}

\subsection{Models, Harnesses, and Budgets}
\label{app:experiment-setup}

\paragraph{Evaluation snapshot.}
Our main experiment was conducted during August 13--19, 2026.
We report this evaluation window because model updates may affect
performance over time; results obtained at other dates may therefore differ.
We run each configuration once, since agents in our predominantly agentic
setting receive continual feedback from the Lean kernel, which keeps
outcomes stable across runs.

\paragraph{Model access and hardware.}
We accessed \texttt{deepseek-v4-flash} through the OpenRouter API and ran
experiments with the other open-source models on two NVIDIA A6000 GPUs.
For OpenAI models, we used Codex CLI (version \texttt{0.145.0}) with a Max
subscription; for Claude models, we used Claude Code (version
\texttt{2.1.241}) with a Max subscription. All closed-source models were run
at medium reasoning effort in both CoT and agentic modes.

\paragraph{Lean environment.}
All experiments used Lean \texttt{4.27.0-rc1} and
Mathlib \texttt{v4.27.0-rc1}.

\paragraph{Agentic time budgets and termination.}
In agentic mode, we set per-instance time limits of 1,200 seconds for
auto-formalization, 2,400 seconds for theorem proving, and 3,600 seconds
for proof verification. No closed-source model run reached its time limit;
all terminated autonomously. Some open-source model runs reached the time
limit after repeatedly looping without substantive progress. We interpret
this behavior as a limitation of the models' ability to make progress rather
than evidence of an insufficient time budget. Based on these observed
trajectories, we do not expect terminating such stalled runs to materially
affect the reported results.

\paragraph{CoT output budgets and scoring.}
In CoT mode, we impose neither a wall-clock timeout nor an additional
output-token cap. Each single-turn response is instead bounded by the
model's native maximum output allowance, which cannot be exceeded and
includes thinking tokens. For GPT-5.6-series models and Claude-Opus-5,
this maximum is 128,000 tokens. Responses that exhaust the model's native
limit without producing a valid final output are treated as
invalid and scored as incorrect.

\paragraph{Agent affordances.}
All agent evaluations run inside an offline sandbox containing only the task's Lean project. The
agent may read and write files within it, search the local Mathlib source, and invoke \texttt{lake} to compile the project and read
the resulting Lean messages, which is its only channel for feedback on correctness. All other
affordances are disabled, including web search, network access of any kind, package installation,
and access to files outside the project directory. Each problem runs in a fresh sandbox.

\subsection{Auto-formalization Evaluator Design}
\label{app:beq-evaluator}
Two of the evaluated models, GPT-5.6-Sol and Claude-Opus-5, also act as evaluators.
This differs fundamentally from LLM-as-a-judge setups~\citep{zheng2023judging}, since the evaluator renders no verdict and
its sole function is to search for Lean proofs, $S \vdash S^\star$ and $S^\star \vdash S$ for BEq
and a refutation for validity, all of which are accepted or rejected by the Lean kernel.
Equivalence and refutation are therefore established by the kernel rather than by the agent's
opinion, and no disposition toward a particular statement can make Lean accept a proof that does
not typecheck.
The only latitude an evaluator has is how hard it searches, which mainly affects recall, since
the gates of Appendix~\ref{app:beq-gates} can only reject.
We use two evaluators so that every model, including the two evaluators themselves, which check
each other, is always assessed by at least one external evaluator rather than being judged solely
by itself.
BEq accepts equivalence verified by either evaluator and validity requires no refutation from
either, so in both cases an evaluator contributes only Lean-certified proofs and never withholds
credit from another model, while the union of the two yields tighter estimates of the true correctness
rate.

\paragraph{Recall of the agentic protocol.}
To quantify the recall gained by agentic proof search, we rescore every
auto-formalization output with BEq$^{+}$~\citep{poiroux2025reliable}, a
deterministic symbolic metric that attempts each direction of the
equivalence with a fixed tactic script and no language model, namely
\texttt{exact?} restricted to the other statement, then \texttt{apply} or
\texttt{convert} followed by automation such as \texttt{tauto} and
\texttt{simp\_all\_arith!}
(Table~\ref{tab:beq-restricted}). BEq$^{+}$ certifies at most 5.8\% of any
model's statements, whereas the gated agentic protocol certifies 27.5\% for
Claude-Opus-5. It also fails to separate models, since all ten closed-source
cells lie between 3.3\% and 5.8\%, whereas agentic BEq spans 13.3\% to 27.5\%.
It reflects the transformations
that research-level statements require. Unfolding a definition, reordering
binders, or rewriting a bound into an equivalent form is rarely closed by a fixed tactic script, so symbolic
search leaves many equivalences uncertified.
To confirm that agentic certifications are genuine, the authors manually
inspected 20 randomly sampled pairs certified by agentic BEq, comprising 40
directional proofs, and found every proof to be a genuine derivation of one
statement from the other.

\begin{table}[H]
\centering
\caption{Auto-formalization equivalence rates (\%) on 120 theorems under
the symbolic BEq$^{+}$ metric~\citep{poiroux2025reliable} and under our
gated agentic BEq protocol.}
\label{tab:beq-restricted}
\small
\setlength{\tabcolsep}{8pt}
\renewcommand{\arraystretch}{1.1}
\begin{tabular}{l cc cc}
\toprule
\multirow{2}{*}{\textbf{Model}}
& \multicolumn{2}{c}{\textbf{BEq$^{+}$}}
& \multicolumn{2}{c}{\textbf{Agentic BEq (ours)}} \\
\cmidrule(lr){2-3}\cmidrule(lr){4-5}
& \textbf{CoT} & \textbf{Agent} & \textbf{CoT} & \textbf{Agent} \\
\midrule
GPT-5.6-Luna     & 4.2 & 5.0 & 13.3 & 17.5 \\
GPT-5.6-Terra    & 5.0 & 5.0 & 13.3 & 18.3 \\
GPT-5.6-Sol      & 5.8 & 4.2 & 20.8 & 25.0 \\
Claude-Sonnet-5  & 3.3 & 5.0 & 15.0 & 17.5 \\
Claude-Opus-5    & 5.0 & 5.0 & 23.3 & 27.5 \\
\midrule
DeepSeek-V4 Flash & 1.7 & 3.3 & 10.0 & 15.0 \\
Gemma-4 26B-A4B   & 0.0 & 0.0 & 0.0 & 0.0 \\
Qwen3.5-9B        & 0.0 & 0.0 & 0.0 & 0.0 \\
\bottomrule
\end{tabular}
\end{table}

\subsection{Gates against Spurious Equivalence}
\label{app:beq-gates}
Because every gold statement is a true theorem, a Lean proof of
$S \to S^\star$ can in principle ignore $S$ and prove $S^\star$ from
scratch, and when $S$ is itself true the reverse direction can ignore
$S^\star$ in the same way. Mutual derivability would then certify only that
both statements are provable, not that they mean the same thing. The
original BEq avoids this by restricting the evaluator to a whitelist of
tactics and by requiring the transformed goal to be definitionally equal to
the other statement~\citep{liu2025rethinking}. We adopt the \emph{Normal}
tactic whitelist of \citet{liu2025rethinking}, namely \texttt{apply},
\texttt{cases'}, \texttt{constructor}, \texttt{exact}, \texttt{exact?},
\texttt{ext}, \texttt{have}, \texttt{intro}, \texttt{intros}, \texttt{rw},
and \texttt{use}. Because our evaluators are agents, we additionally pass
every accepted direction through three gates that target the three ways a proof can succeed without a genuine
derivation. The \emph{strip gate} removes the hypothesis encoding the
source statement from the theorem signature and recompiles the unchanged
proof; a proof that still compiles never used the source and is rejected.
The \emph{no-source gate} removes the source statement's declaration from
the file and reruns the evaluator's proof search on the target alone under
the same budget; if the target can be proved without the source, the
direction carries no evidence of equivalence and is rejected. The
\emph{bridge gate} targets proofs that use the source statement but supply
a substantive auxiliary lemma absent from it, which would let a weaker
statement pass. The evaluator prompt forbids introducing such lemmas, and an
LLM screen inspects every accepted proof for added mathematics; flagged
directions are rejected. A pair counts as BEq-equivalent only if both
directions survive all three gates, and all BEq figures in the paper are
computed after gating.

\section{Additional Forward-Construction Analysis}
\label{app:proof-search-analysis}

\subsection{Theorem-Proving}
\label{app:experiment-theorem-proving}

Unless stated otherwise, theorem-proving trajectory analyses use medium effort
and a time limit of 2,400 seconds. They cover 60 problems at the graduate
level and 20 papers at the research level with 60 checked targets. Observable
actions are tool calls or text output events. Output tokens include thinking.

\subsubsection{Answer-File Error Trajectories}
\label{app:compile-errors}

\begin{figure}[H]
    \centering
    \includegraphics[width=0.5\linewidth]{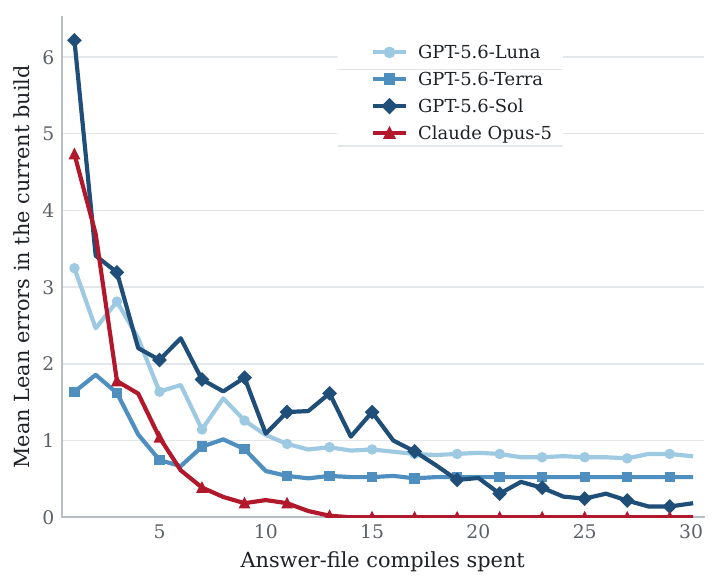}
    \caption{\textbf{Answer-file error trajectories.} Mean Lean errors by
    compilation count, carrying
    final counts forward for completed runs. Both graduate and research levels are pooled;
    runs require at least three answer-file compilations, excluding scratch probes.}
    \label{fig:appendix-compile-errors}
\end{figure}

Across graduate and research problems, the mean number of Lean errors
falls below one at the sixth compilation for Opus, compared with the
seventeenth for Sol (Figure~\ref{fig:appendix-compile-errors}). Opus is
therefore substantially more efficient than Sol at reducing errors in terms
of compilation rounds. Even the strongest model still relies on repeated
Lean feedback to refine its proof
attempts. A compilation without errors does not guarantee a complete proof,
since \texttt{sorry} produces only a warning.

\subsubsection{Budget Curves and Per-Problem Spend}
\label{app:budget-curves}

\begin{figure}[H]
    \centering
    \includegraphics[width=0.88\linewidth]{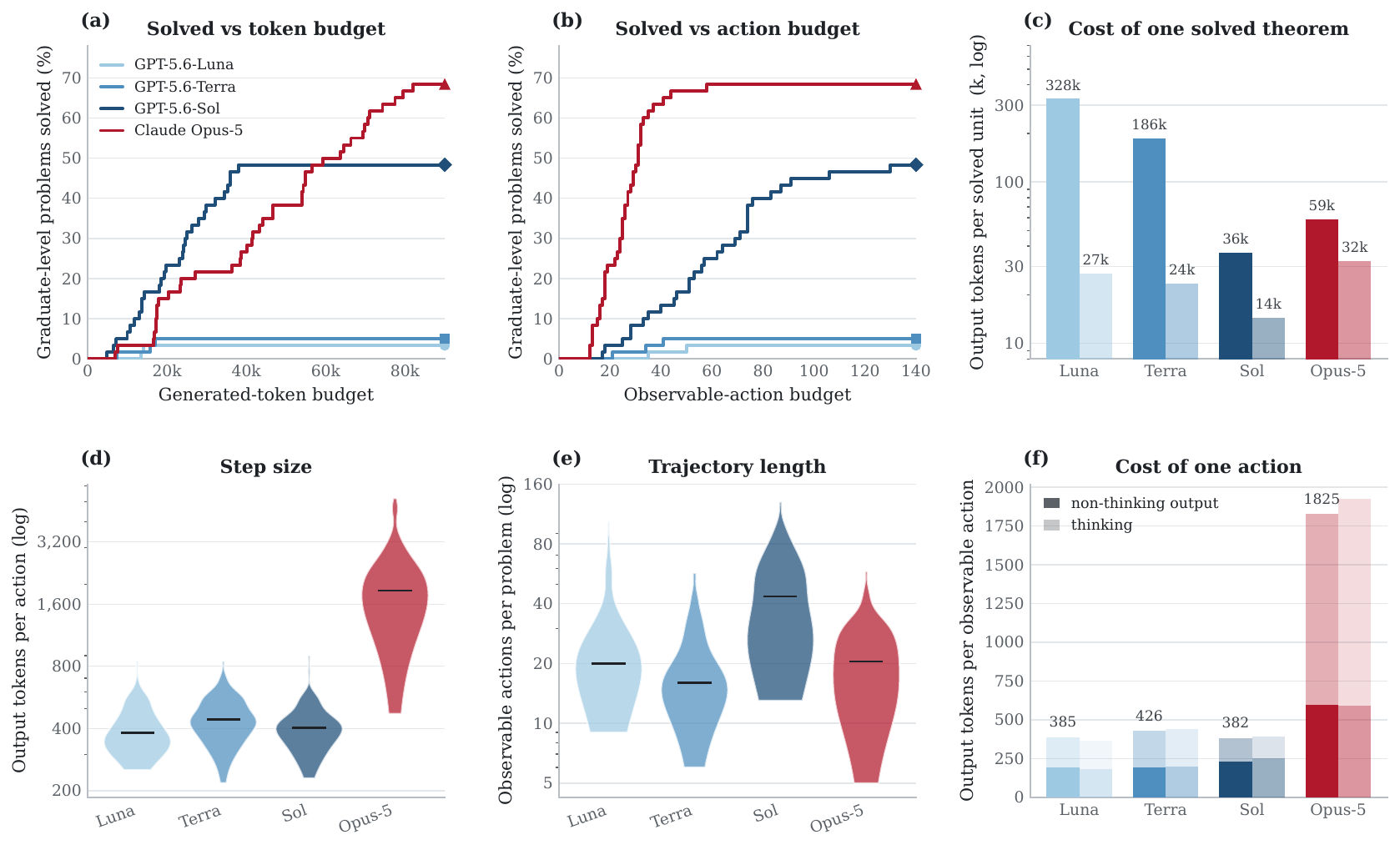}
    \caption{\textbf{Budget curves and per-problem spend.}
    (a)--(b) Solve rate at the graduate level by token and action budget.
    (c) Tokens per solved unit. (d) Tokens per action. (e) Actions per problem.
    (f) Non-thinking and thinking tokens per action. Panels (c) and (f)
    distinguish the graduate level (saturated) from the research level
    (lighter); (d)--(e) pool both.
    GPT thinking counts use \texttt{reasoning\_output\_tokens}; Opus uses
    harness-reported estimates as a lower bound.}
    \label{fig:appendix-budget}
\end{figure}

Opus gains coverage faster as the action budget increases, but Sol uses
fewer tokens per solved theorem. On graduate problems, Sol uses about
36k tokens per solved theorem, compared with 59k for Opus
(Figure~\ref{fig:appendix-budget}(c)). Opus uses fewer but longer actions,
so its advantage in action efficiency does not translate into lower token
cost per solved theorem.

\subsubsection{Decomposition Quality}
\label{app:decomposition-quality}

\begin{figure}[H]
\centering
\includegraphics[width=0.75\linewidth]{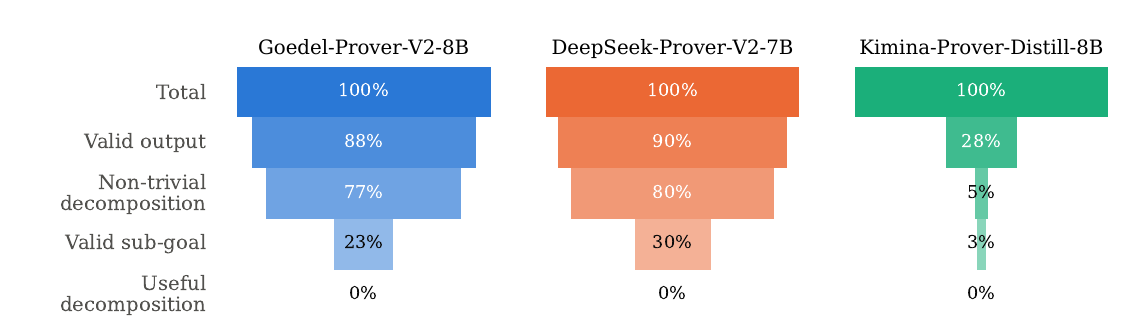}
\caption{Decomposition funnel on 60 theorems per model; percentages use
all 60 attempts.}
\label{fig:decomposition-funnel}
\end{figure}

We test three specialized provers on 60 graduate theorems each, filtering
for non-empty output, non-trivial decomposition, well-typed subgoals, and
a recognizable strategy judged by GPT-5.6-Sol using predefined rubrics.
Only 18.9\% of attempts have well-typed subgoals; none are judged useful,
and Sol completes none of their proof skeletons
(Figure~\ref{fig:decomposition-funnel}). This result shows specialized Lean provers do not have the ability to decompose ML theorems into useful subgoals.

\subsubsection{Repeated Sampling Does Not Rescue Specialized Provers}
\label{app:prover-pass32}

The 0.0\% rates reported in Table~\ref{tab:lean_main_results} are obtained under a single
attempt per problem, which leaves open whether repeated sampling would recover some successes.
We therefore re-evaluate the three specialized provers with pass@32, counting a problem as solved
if any of 32 independent samples yields a Lean-accepted proof without \texttt{sorry} or newly
introduced axioms. Table~\ref{tab:prover-pass32} shows that all three remain at 0.0\% on both
splits.

\begin{table}[H]
\centering
\caption{Specialized provers under pass@32 (\%).}
\label{tab:prover-pass32}
\small
\setlength{\tabcolsep}{8pt}
\renewcommand{\arraystretch}{1.15}
\begin{tabular}{lcc}
\toprule
\textbf{Model} & \textbf{Graduate} & \textbf{Research} \\
\midrule
Kimina-Prover-Distill-8B & 0.0 & 0.0 \\
DeepSeek-Prover-V2-7B & 0.0 & 0.0 \\
Goedel-Prover-V2-8B & 0.0 & 0.0 \\
\bottomrule
\end{tabular}
\end{table}

\subsubsection{Evaluation on miniF2F}
\label{app:minif2f}

On miniF2F, the three specialized provers all solve at least 55.0\% of the problems, on par
with GPT-5.6-Sol and above Terra and Luna. The ranking reverses on the subgoals in
Table~\ref{tab:per-step-proving}, where no prover exceeds 18.7\% while even the weakest GPT-5.6
variant reaches 52.0\%. This suggests that the provers' ability does not generalize from
competition-style mathematics to machine learning theory. The results of miniF2F are in Table~\ref{tab:minif2f}.

\begin{table}[H]
\centering
\caption{Pass@1 on a 20-problem miniF2F subset (\%).}
\label{tab:minif2f}
\small
\setlength{\tabcolsep}{8pt}
\renewcommand{\arraystretch}{1.15}
\begin{tabular}{lc}
\toprule
\textbf{Model} & \textbf{Pass@1} \\
\midrule
GPT-5.6-Luna & 30.0 \\
GPT-5.6-Terra & 50.0 \\
GPT-5.6-Sol & 60.0 \\
\midrule
Kimina-Prover-Distill-8B & 60.0 \\
DeepSeek-Prover-V2-7B & 55.0 \\
Goedel-Prover-V2-8B & 65.0 \\
\bottomrule
\end{tabular}
\end{table}

\subsection{Proof-Verification}
\label{app:experiment-proof-verification}

\subsubsection{Counterexample Construction Behavior}
\label{app:counterexample-behaviour}

\begin{figure}[H]
\centering
\includegraphics[width=0.62\linewidth]{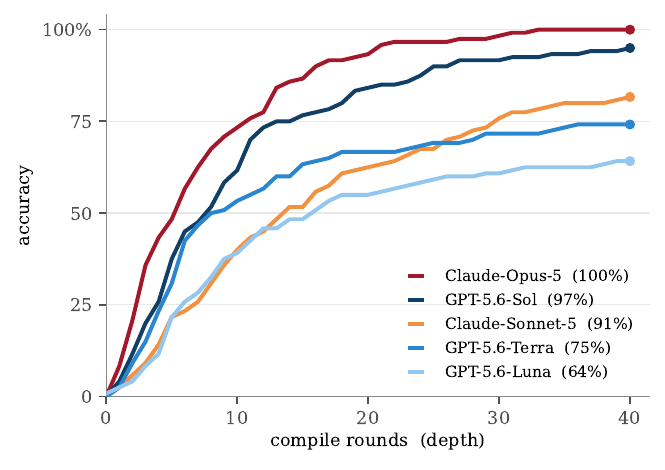}
\caption{Counterexample accuracy by Lean compilation round. The horizontal axis is truncated at 40 rounds; the values in the legend are the final success rates after all rounds (cf. Table~\ref{tab:perturbed-refutation}).}
\label{fig:counterexample-behaviour}
\end{figure}

Even Opus needs about five attempts to reach 50\% accuracy
(Figure~\ref{fig:counterexample-behaviour}). This suggests that models rely
mainly on repeated machine verification to find counterexamples through
trial and error. Their
mathematical intuition alone remains insufficient to reliably identify
why a claim fails and construct a counterexample directly.

\section{Additional Backward-Verification Analysis}
\label{app:proof-verification-analysis}

\subsection{Error Criteria}
\label{app:proof-verification-error-criteria}

Errors are assessed at the earliest invalid step. A correct final conclusion
or a later correction does not excuse an earlier error.
ML papers and even textbooks routinely tolerate loose bounds, compressed
notation, and omitted routine conditions. To adapt our criteria to how ML
theory is actually written, Table~\ref{tab:proof-verification-errors} lists
the error types subject to the exemptions in
Table~\ref{tab:proof-verification-exemptions}.

\begin{table}[H]
\centering
\caption{Error types and criteria for proof verification.}
\label{tab:proof-verification-errors}
\small
\setlength{\tabcolsep}{5pt}
\renewcommand{\arraystretch}{1.15}
\begin{tabularx}{\linewidth}{>{\raggedright\arraybackslash}p{0.28\linewidth} >{\raggedright\arraybackslash}X}
\toprule
\textbf{Type} & \textbf{Criterion} \\
\midrule
False statement or computation
& An equation, inequality, constant, index, or calculation is invalid as written. \\
Invalid inference
& A necessary case is omitted or a quantifier shift is invalid. \\
Unjustified application
& A required assumption is unavailable or a cited result does not apply, subject to the exemptions below. \\
\bottomrule
\end{tabularx}
\end{table}

\begin{table}[H]
\centering
\caption{Exemptions from error annotation in proof verification.}
\label{tab:proof-verification-exemptions}
\small
\setlength{\tabcolsep}{5pt}
\renewcommand{\arraystretch}{1.15}
\begin{tabularx}{\linewidth}{>{\raggedright\arraybackslash}p{0.28\linewidth} >{\raggedright\arraybackslash}X}
\toprule
\textbf{Case} & \textbf{Criterion} \\
\midrule
Loose bound
& The bound remains valid. \\
Notation, or source compression
& The intended mathematics is unambiguous or valid under a standard convention; brevity alone is not an error. \\
Omitted boundary case
& The case is vacuous, trivially true, or excluded by the hypotheses. \\
Omitted regularity details
& Routine conventions. \\
Implicit justification
& ``Standard'' or ``clearly'' alone is not an error; flag only when the intended result can be identified and shown not to apply. \\
Unrepeated assumption
& The assumption appears elsewhere in the supplied context. \\
\bottomrule
\end{tabularx}
\end{table}

\subsection{Formalization Analysis}
\label{app:faithfulness-details}

Our benchmark evaluates models in a realistic theory-review setting:
they receive natural-language papers, not gold formalizations, and use Lean
as a tool to locate errors. Formalization is therefore part of the model's
reasoning process rather than a trusted input. We measure success by exact
agreement with the annotated first-error location, or by correctly reporting
no error for a fully correct group. A correct prediction thus counts as task
success even if an intermediate formalization is imperfect; this measures
error-localization utility. Proof verification can be viewed as a
composition of the two forward-construction tasks. The model first
formalizes each NL step into a Lean statement and then proves or refutes
that statement. Auto-formalization and theorem-proving
(Tables~\ref{tab:autoformalization_results} and~\ref{tab:lean_main_results})
evaluate these two abilities in isolation, so proof verification measures
how well models combine them to localize errors.

Since auto-formalization reaches at most 27.5\% BEq
(Table~\ref{tab:autoformalization_results}), step formalizations are
unlikely to be fully faithful either. We therefore separately analyze
formalization faithfulness. Lean can certify proofs of altered versions
of erroneous steps, and models can produce opposite verdicts for the same
source step. Table~\ref{tab:faithfulness} reports these two diagnostics,
Flawed Step Proved and Peer Conflict, in agent mode; they reveal specific
failure modes rather than measure overall formalization accuracy.

Let $c$ index the twenty configurations of model, verification rule, and mode,
and let $s$ denote a source step. Write $P_{c,s}$ for its generated Lean
proposition and $V_{c,s}\in\{\mathsf{proved},\mathsf{refuted},\mathsf{none}\}$ for a proof, a refutation,
or no verdict. 

\paragraph{Flawed Step Proved.}
Lean accepts a proof of the generated proposition at the annotated erroneous
step. When the source inference is false, this indicates that the model has
changed its meaning, for example by adding an assumption that removes the
error. Let $E_s$ indicate an annotated erroneous step and $B_{c,s}$ indicate
that the proposition and proof pass the substantive filter. This filter
excludes conclusions that merely repeat hypotheses, combine hypotheses,
assert \texttt{True}, or relate an expression to itself, as well as proofs
using only trivial tactics or direct reuse of hypotheses.
\begin{equation}
\mathrm{FSP}_{c,s}
=\mathbf{1}\!\left\{E_s=1,\ V_{c,s}=\mathsf{proved},\ B_{c,s}=1\right\}.
\label{eq:faith-gsp}
\end{equation}

\paragraph{Peer Conflict.}
The same model proves and refutes its respective formalizations of the same
source step across its two agent configurations. Let $n_{\mathrm{p}}(s)$ and
$n_{\mathrm{r}}(s)$ count these two groups. Their smaller count measures the extent of disagreement. Opposite
verdicts imply that the formalizations cannot all preserve the same source
meaning, but do not establish which translation is wrong. This diagnostic
does not depend on the benchmark label, and the minority verdict is not
necessarily the incorrect one.
\begin{equation}
\mathrm{PCC}_s=\min\!\left(n_{\mathrm{p}}(s),n_{\mathrm{r}}(s)\right).
\label{eq:faith-pcc}
\end{equation}

\begin{table}[H]
\centering
\caption{Formalization diagnostic rates in agent mode.}
\label{tab:faithfulness}
\small
\setlength{\tabcolsep}{5pt}
\renewcommand{\arraystretch}{1.12}
\begin{tabular}{l r r}
\toprule
\textbf{Model} & \textbf{Flawed Step Proved} ($n=60$) & \textbf{Peer Conflict} ($n=120$) \\
\midrule
Claude-Opus-5   & 26.7\% & 13.3\% \\
GPT-5.6-Sol     & 13.3\% & 29.2\% \\
\bottomrule
\end{tabular}
\end{table}

Missing verdicts can hide both patterns, while translations that change
the meaning without changing the truth value can escape these checks.
Low rates therefore do not by themselves establish faithful formalization.

\subsection{Agentic NL versus FL Refute}
\label{app:nl-baseline}

To measure what the Lean pipeline adds beyond NL, we run
an agentic NL baseline on the same 120 problems. We compare this with FL Refute in the agentic setting through the same harnesses as
Table~\ref{tab:wrong_proof_results}. Under NL the agent receives no
Lean project. It works on the theorem group in natural language and must
either declare the group correct or name the flawed theorem, the step, and
the error class.
Requiring the class guards against guessing, since naming the right step
without the right reason earns no credit. To avoid over penalizing, each flawed group is annotated with two admissible
error classes, and matching either one counts. An NL prediction on a flawed
group is correct only when theorem, step, and class all match, and a flag on
the wrong step or with the wrong class counts as both a false positive and a
false negative, as in Section~\ref{sec:benchmark-construction}.
Table~\ref{tab:nl-vs-fl} reports
the four metrics.

\begin{table}[H]
\centering
\caption{NL versus FL Refute on the 120 proof-verification problems, both in
the agentic setting (\%). NL accuracy counts every correct group the model
passes, whereas FL Refute passes a correct group only when every step
compiles. $\Delta$F1 is FL Refute minus NL in percentage points.}
\label{tab:nl-vs-fl}
\small
\setlength{\tabcolsep}{5pt}
\renewcommand{\arraystretch}{1.12}
\begin{tabularx}{\linewidth}{>{\raggedright\arraybackslash}X l *{5}{C{1.5cm}}}
\toprule
\textbf{Model} & \textbf{Method} & \textbf{Precision} & \textbf{Recall} &
\textbf{Accuracy} & \textbf{F1} & $\boldsymbol{\Delta}$\textbf{F1} \\
\midrule
\multirow{2}{*}{Claude-Opus-5}
 & NL        & 59.2 & 48.3 & 69.2 & 53.2 & \multirow{2}{*}{$+8.5$} \\
 & FL Refute & 61.7 & 61.7 & 67.5 & 61.7 & \\
\midrule
\multirow{2}{*}{Claude-Sonnet-5}
 & NL        & 43.9 & 30.0 & 60.8 & 35.6 & \multirow{2}{*}{$+6.2$} \\
 & FL Refute & 46.0 & 38.3 & 55.0 & 41.8 & \\
\midrule
\multirow{2}{*}{GPT-5.6-Sol}
 & NL        & 42.5 & 56.7 & 55.0 & 48.6 & \multirow{2}{*}{$-10.4$} \\
 & FL Refute & 30.9 & 50.0 & 39.2 & 38.2 & \\
\midrule
\multirow{2}{*}{GPT-5.6-Terra}
 & NL        & 41.3 & 51.7 & 55.0 & 45.9 & \multirow{2}{*}{$-16.0$} \\
 & FL Refute & 27.0 & 33.3 & 32.5 & 29.9 & \\
\midrule
\multirow{2}{*}{GPT-5.6-Luna}
 & NL        & 33.7 & 48.3 & 43.3 & 39.7 & \multirow{2}{*}{$-21.8$} \\
 & FL Refute & 15.3 & 21.7 & 19.2 & 17.9 & \\
\bottomrule
\end{tabularx}
\end{table}

\paragraph{Claude verifies conservatively, GPT verifies too strictly.}
Under NL the two families fail in opposite ways. Both Claude agents have
precision well above recall, 59.2 against 48.3 for Opus-5. They rarely flag
a correct group, and the flags they raise are usually right, but they let
many real errors through. All three GPT agents have recall above precision. They catch most real errors but object to correct proofs almost
as often. One family under-reports and the other over-reports, and this
difference decides what Lean does for each of them.

\paragraph{Lean helps Claude by making the machine expose the error.}
The gain for Claude is recall. Under NL, Opus-5 recovers only 48.3 of the
real errors, because a conservative verifier does not commit to an error it
merely suspects. Under FL Refute it does not have to. The agent formalizes
the suspicious step, the kernel confirms the counterexample, and the
machine supplies the confidence the agent lacked. Recall rises to 61.7 for
Opus-5 and from 30.0 to 38.3 for Sonnet-5, while precision stays where it
was, so every additional flag is a real error that NL had let through.

\paragraph{Lean hurts GPT by certifying its over-reporting.}
For GPT both precision and recall fall, and one habit explains both.
Over-reporting gets correct groups flagged and gets flawed groups flagged
too early, before the real error, so the earliest-flag rule reports a sound
step instead. The agents are already over-strict, and unfaithful
formalization aggravates it, since Lean certifies a refutation of the
agent's own formalization of a sound step as readily as one of a genuine
error.

\section{Case Studies}
\label{app:case-studies}

These cases illustrate theorem proving, proof verification, and the
verification failure modes analyzed in Appendix~\ref{app:proof-verification-analysis}. For the theorem-proving cases, the displayed Lean programs
are shortened to the theorem interface and the proof steps most relevant to the
case; the benchmark files contain the complete compilable files.

\subsection{Graduate-Level Forward Construction}
\label{app:case-edu-forward}

The graduate-level item \texttt{ch13:proposition:13\_2}~\citep[Section~13, Proposition~13.2]{hardt2020ee227c} characterizes the normal cone
of an intersection with an affine set under a relative-interior constraint
qualification.

\begin{tcolorbox}[
  breakable, enhanced jigsaw,
  title=Natural-language problem, colback=white
]
Let $\Omega\subseteq\mathbb R^d$ be closed and convex, and let
$\mathcal A=\{x:Ax=b\}$. Suppose that
$\operatorname{ri}(\Omega)\cap\mathcal A\neq\varnothing$.
Then, for any $x\in\Omega\cap\mathcal A$,
\[
  N_{\Omega\cap\mathcal A}(x)
  =N_\Omega(x)+\{A^\top\lambda:\lambda\in\mathbb R^n\}.
\]
\end{tcolorbox}

\begin{tcolorbox}[
  breakable, enhanced jigsaw, top=-5pt, bottom=-5pt,
  title=Lean statement (proof omitted)
]
\begin{lstlisting}[
  style=lean, frame=none, mathescape=true,
  basicstyle=\small\ttfamily
]
def normalCone {E : Type*} [NormedAddCommGroup E] [InnerProductSpace Real E]
    (S : Set E) (x : E) : Set E :=
  {u | forall z, z $\in$ S -> inner Real (z - x) u <= 0}

theorem ch13_proposition_13_2
    {d n : Nat}
    (Omega : Set (EuclideanSpace Real (Fin d)))
    (hOmegaClosed : IsClosed Omega) (hOmegaConvex : Convex Real Omega)
    (A : EuclideanSpace Real (Fin d) $\to_{\ell}$[Real] EuclideanSpace Real (Fin n))
    (b : EuclideanSpace Real (Fin n))
    (affine : Set (EuclideanSpace Real (Fin d)))
    (hAffine : affine = {x | A x = b})
    (hCQ : (intrinsicInterior Real Omega $\cap$ affine).Nonempty)
    (x : EuclideanSpace Real (Fin d)) (hx : x $\in$ Omega $\cap$ affine) :
    normalCone (Omega $\cap$ affine) x
      = normalCone Omega x
        + Set.range (fun mu : EuclideanSpace Real (Fin n) =>
            (LinearMap.adjoint A) mu) := by
  sorry
\end{lstlisting}
\end{tcolorbox}

\paragraph{Gold proof.}
The following Lean skeleton is schematic: ellipses denote omitted context,
statements, and proof steps, not a standalone compilable proof.

\begin{tcolorbox}[
  breakable, enhanced jigsaw, top=-5pt, bottom=-5pt,
  title=Gold proof (Lean skeleton)
]
\begin{lstlisting}[
  style=lean, frame=none, mathescape=true,
  basicstyle=\small\ttfamily
]
have hxOmega := hx.1
have hxAffine := hx.2
obtain $\langle$x0, hx0ri, hx0Affine$\rangle$ := hCQ
...
have hdiffH : x0 - x $\in$ H := by ...
have hdiffL : x0 - x $\in$ L := by ...
have hdiffS : x0 - x $\in$ S := by ...
have hgen (z : EuclideanSpace Real (Fin d))
    (hz : z $\in$ Omega) : ... := by ...
have hstep : forall l : L, exists c : Real, 0 < c /\ ... := by
  ...
apply Set.Subset.antisymm
$\cdot$ ...
$\cdot$ ...
\end{lstlisting}
\end{tcolorbox}

\subsection{Research-Level Forward Construction}
\label{app:case-research-forward}

The research-level item \texttt{v10-duchi09a::theorem6} bounds the regret of
forward--backward splitting (FoBoS)~\citep{duchi2009fobos}.

\begin{tcolorbox}[
  breakable, enhanced jigsaw,
  title=Natural-language problem, colback=white
]
Assume $\lVert w_t-w^*\rVert\leq D$ for all iterations and that the
subgradient sets $\partial f_t$ and $\partial r$ are bounded in norm by
$G$. For any $c>0$, FoBoS with $\eta_t=c/\sqrt t$ satisfies
\[
  R_{f+r}(T)
  \leq 2GD+\left(\frac{D^2}{2c}+7G^2c\right)\sqrt T.
\]
\end{tcolorbox}

\begin{tcolorbox}[
  breakable, enhanced jigsaw, top=-5pt, bottom=-5pt,
  title=Lean statement (proof omitted)
]
\begin{lstlisting}[
  style=lean, frame=none, mathescape=true,
  basicstyle=\small\ttfamily
]
def IsFoBoSOnlineRun (f : Nat -> E -> Real) (r : E -> Real)
    (w gf gr : Nat -> E) (eta : Nat -> Real) : Prop :=
  (forall t, HasSubgradientAt (f t) (gf t) (w t)) /\
  (forall t, HasSubgradientAt r (gr t) (w t)) /\
  (forall t, w (t + 1) = w t - eta t $\bullet$ gf t - eta t $\bullet$ gr (t + 1))

def Regret (f : Nat -> E -> Real) (r : E -> Real)
    (w : Nat -> E) (wstar : E) (T : Nat) : Real :=
  (Finset.Icc 1 T).sum
    (fun t => f t (w t) + r (w t) - (f t wstar + r wstar))

theorem theorem6
    (f : Nat -> E -> Real) (r : E -> Real)
    (w gf gr : Nat -> E) (eta : Nat -> Real) (D G c : Real)
    (wstar : E)
    (hconvf : forall t, ConvexOn Real Set.univ (f t))
    (hconvr : ConvexOn Real Set.univ r)
    (hfnn : forall t x, 0 <= f t x) (hrnn : forall x, 0 <= r x)
    (hrun : IsFoBoSOnlineRun f r w gf gr eta)
    (hD : forall t, 1 <= t -> norm (w t - wstar) <= D) (hDnn : 0 <= D)
    (hGf : forall t x g, HasSubgradientAt (f t) g x -> norm g <= G)
    (hGr : forall x g, HasSubgradientAt r g x -> norm g <= G)
    (hGnn : 0 <= G) (hc : 0 < c)
    (hEta : forall t, 1 <= t -> eta t = c / Real.sqrt t)
    (T : Nat) (hT : 0 < T) :
    Regret f r w wstar T
      <= 2 * G * D + (D ^ 2 / (2 * c) + 7 * G ^ 2 * c) * Real.sqrt T := by
  sorry
\end{lstlisting}
\end{tcolorbox}

\paragraph{Gold proof.}
The displayed statement omits the surrounding namespace and ambient-space
context, and its placeholder only suppresses the proof for presentation.
As above, ellipses in the Lean skeleton denote omitted material.

\begin{tcolorbox}[
  breakable, enhanced jigsaw, top=-5pt, bottom=-5pt,
  title=Gold proof (Lean skeleton)
]
\begin{lstlisting}[
  style=lean, frame=none, mathescape=true,
  basicstyle=\small\ttfamily
]
obtain $\langle$hsf, hsr, hupd$\rangle$ := hrun
set A := fun t => norm (w t - wstar) ^ 2
set B := fun t : Nat => Real.sqrt t / (2 * c)
have hstep : forall t, t $\in$ Finset.Icc 1 T -> ... := by
  ...
have hreg : Regret f r w wstar T <= ... := by
  ...
have hsum2 :
    (Finset.Icc 1 T).sum
      (fun t => (c / Real.sqrt t / 2) * G ^ 2)
      <= c * G ^ 2 * Real.sqrt T := by
  ...
have hAD : forall t, 1 <= t -> A t <= D ^ 2 := by
  ...
...
have habel := abel_bound A B (D ^ 2) hAD hB0 hBm T hT
have hlast : r (w 1) - r (w (T + 1)) <= 2 * G * D := by
  ...
linarith
\end{lstlisting}
\end{tcolorbox}

\subsection{Agentic Proof Verification}
\label{app:case-proof-verification}

For this case, we choose an instance with a wrong proof step~\citep{yang2019mirrorpolicy}. The flawed step is Eq.~(40) of arXiv version~2 of that paper; equation numbering differs across its versions.
Claude-Opus-5 correctly localizes the error 
to T2 step~3 under agentic FL Refute.

\begin{tcolorbox}[
  breakable, enhanced jigsaw,
  title=Source theorem and erroneous step, colback=white
]
The mirror policy optimization theorem uses the averaged gradient estimator
\[
  \widehat g_k=\frac{1}{k}\sum_{i=1}^k g_i,
  \qquad
  g_i=\left.\sum_t\nabla_\theta\log\pi_\theta(a_t\mid s_t)
      R(\tau_i)\right|_{\theta=\theta_i}.
\]
Under bounded score and Hessian of $\log\pi_\theta$, it claims the following
bound on the expected squared Bregman gradient at $\widetilde\theta_N$:
\[
  \frac{J(\theta^*)-J(\theta_1)
        +(\sigma^2/\zeta)\sum_{k=1}^N\alpha_k/k}
       {\sum_{k=1}^N(\zeta\alpha_k-L\alpha_k^2)}.
\]
Step~3 of the proof, Eq.~(40), asserts
\[
  \mathbb E[-g_k]=\mathbb E[-\widehat g_k]=-\nabla J(\theta_k).
\]
\end{tcolorbox}

\paragraph{The error.}
Even when each trajectory estimator is unbiased at its own iterate,
linearity of expectation gives
\[
  \mathbb E[\widehat g_k]
  =\frac{1}{k}\sum_{i=1}^k\mathbb E[\nabla J(\theta_i)],
\]
not, in general, $\mathbb E[\nabla J(\theta_k)]$.
The running average is therefore not generally unbiased at the current iterate.

\paragraph{Lean-checked refutation.}
The agent formalizes T2 step~3 as a claim that a sequence's running mean
always equals its final term. Taking $\mathrm{gradJ}(i)=i$ and $k=2$ gives
$1.5\neq2$:

\begin{tcolorbox}[
  breakable, enhanced jigsaw, top=-5pt, bottom=-5pt,
  title=Refutation of the formalized step
]
\begin{lstlisting}[
  style=lean, frame=none, mathescape=true,
  basicstyle=\small\ttfamily
]
theorem refute_running_mean :
    Not (forall (gradJ : Nat -> Real) (k : Nat), 1 <= k ->
      (1 / (k : Real)) * (Finset.Icc 1 k).sum gradJ = gradJ k) := by
  intro h
  have := h (fun i => (i : Real)) 2 (by norm_num)
  norm_num [show Finset.Icc 1 2 = ({1, 2} : Finset Nat) from rfl] at this
\end{lstlisting}
\end{tcolorbox}

Lean certifies this refutation of the formalized claim; its relevance to
the source step depends on faithful translation.

\paragraph{FL Prove versus FL Refute.}
Both agentic modes return the gold location, T2 step~3, but use different
evidence. FL Prove reports the first elaborated step it cannot prove;
FL Refute requires a Lean-checked refutation.

\begin{table}[H]
\centering
\caption{Claude-Opus-5 on item \texttt{SkxpDT4YvS} (arXiv:1906.10462v2) in agent mode.}
\label{tab:case-verification-modes}
\small
\setlength{\tabcolsep}{4pt}
\renewcommand{\arraystretch}{1.15}
\begin{tabularx}{\linewidth}{l >{\raggedright\arraybackslash}X >{\raggedright\arraybackslash}X}
\toprule
& \textbf{FL Prove} & \textbf{FL Refute} \\
\midrule
Rejection evidence & Failure to prove & Lean-checked refutation \\
Reported location & T2 step~3 (correct) & T2 step~3 (correct) \\
Steps proved & 11 & 10 \\
Other step outcomes & 2 failures of proof & 3 refutations \\
Affected steps & T2 step~3; T3 step~2 & T2 steps~3--4; T3 step~2 \\
Refutations accepted & 0 (not requested) & 3 of 3 offered \\
\bottomrule
\end{tabularx}
\end{table}

\section{Prompts}
\label{app:prompts}

\subsection{Auto-Formalization}
\label{app:prompts-auto-formalization}

\begin{tcolorbox}[
  breakable, enhanced jigsaw,
  title=System prompt, colback=white
]
\begin{lstlisting}[
  language={}, frame=none, mathescape=false,
  basicstyle=\tiny\ttfamily, columns=fullflexible,
  keepspaces=true, showstringspaces=false,
  breaklines=true, breakatwhitespace=true
]
You are formalizing mathematics in Lean 4 (Mathlib).

`{answer}` in your working directory is a Lean file whose target theorem has had
its statement replaced by `<<HOLE 1>>`. Your job is to write that statement.

WORKFLOW (do these in order, do not stop early):
 1. Read `{answer}`.
 2. EDIT `{answer}`, replacing `<<HOLE 1>>` with the statement.
 3. Compile:  cd {project} && lake env lean --json $OLDPWD/{answer}
 4. If it reports an error, edit and compile again. Repeat until the only
    message is the expected `declaration uses 'sorry'` warning.
 5. Only then reply DONE, and paste the FINAL compiler output verbatim in your reply, which is the exact text `lake env lean` printed on your last run. 

Step 3 is not optional and not something to skip when the statement "looks right". Writing a Lean statement that elaborates is most of this task; an uncompiled answer is usually wrong in a way you cannot see by reading it.

Your answer is read from the FILE, not from your message. A run that never edits `{answer}` scores zero, however good the reasoning in your reply.

* You MAY and SHOULD look things up in Mathlib. Its source is readable at `{mathlib}` -- use `rg` there when you are unsure of a name, a notation or a binder form (for example whether a sum over a finset is written `in` or the correct alternative), and `#check` / `#print` in a scratch file for a signature. Getting the spelling from Mathlib is not cheating; guessing it is how runs fail.
* Do NOT search for this theorem, its statement, or the benchmark it comes from. They are not on this filesystem and turns spent looking are wasted. The mathematics you are formalizing is in the natural language below and nowhere else.
* Keep the theorem's name, keep its proof as exactly `sorry` -- you are writing a STATEMENT, not a proof -- and change nothing else in the file. The definitions above the theorem are fixed and the statement must be phrased in terms of them.
* Say exactly what the natural language says: no more general, no more specific.
  Compiling is necessary, not sufficient.
\end{lstlisting}
\end{tcolorbox}

\begin{tcolorbox}[
  breakable, enhanced jigsaw,
  title=User prompt, colback=white
]
\begin{lstlisting}[
  language={}, frame=none, mathescape=false,
  basicstyle=\tiny\ttfamily, columns=fullflexible,
  keepspaces=true, showstringspaces=false,
  breaklines=true, breakatwhitespace=true
]
TARGET THEOREM: `{target_name}`

THE STATEMENT TO WRITE (currently a placeholder):
```lean
{masked_statement}
```

NATURAL LANGUAGE:
{nl}

Edit `answer.lean`, compile it from `{project}`, and iterate until it is clean.
\end{lstlisting}
\end{tcolorbox}

\subsection{Theorem-Proving}
\label{app:prompts-theorem-proving}

\begin{tcolorbox}[
  breakable, enhanced jigsaw,
  title=System prompt, colback=white
]
\begin{lstlisting}[
  language={}, frame=none, mathescape=false,
  basicstyle=\tiny\ttfamily, columns=fullflexible,
  keepspaces=true, showstringspaces=false,
  breaklines=true, breakatwhitespace=true,
  literate={—}{{--}}2 {…}{{\ldots}}1 {«}{{\fontencoding{T1}\selectfont\guillemotleft}}1 {»}{{\fontencoding{T1}\selectfont\guillemotright}}1
]
You are an expert Lean 4 / Mathlib prover working AUTONOMOUSLY.

You are given a Lean 4 source file ON DISK whose target theorems (and any helper lemmas) end in `sorry`. Your job: edit that file IN PLACE until it COMPILES CLEANLY with every `sorry` replaced by a real proof.

Work autonomously and persist in solving the target theorems:
- Edit the file directly (Edit/Write/apply_patch).
- Compile-check it yourself as often as you like with:
    cd {lean_project} && lake env lean {workfile}
  It imports Mathlib; a clean compile prints no errors. A remaining `sorry` shows as `declaration uses 'sorry'`.
- Search Mathlib for useful definitions and lemmas. If you cannot quickly find a suitable lemma, PROVE THAT STEP YOURSELF (an inline `have`, or your own private helper lemma derived from Mathlib). A missing library lemma is NEVER a reason to leave a `sorry`.

Hard rules:
- Fill EVERY `sorry`/`admit`; introduce NO `axiom`.
- Do NOT change any theorem/lemma STATEMENT or any `def` body; only replace proof text after `:=`. You MAY add your own private helper lemmas. (Modifying a fixed statement will be rejected by the grader.)
- Do NOT edit anything under the Mathlib library; edit only your task file.
- The GRADER re-compiles your file independently; your own compile runs don't count, so make sure the file on disk is actually correct.

Persistence & scoring (READ THIS CAREFULLY):
- Persist in solving the target theorems. Do NOT stop or give up early because the remaining targets look hard; keep working, searching Mathlib, and trying different approaches. The harness takes WHATEVER is on disk as your answer, so partial progress is never wasted: always leave the file in the best state you can reach.
- Each target theorem is scored INDEPENDENTLY (per-target `#print axioms`): a target counts as solved iff it elaborates AND nothing in its proof term uses `sorry`. A `sorry` left in an UNRELATED target or helper does NOT hurt a target you finished.
- So PRIORITISE FINISHING WHOLE TARGETS, one at a time. Pick the most tractable target (each is flagged `-- TARGET «…»` right above its declaration), prove it end-to-end together with every helper it depends on (no `sorry` anywhere in its dependency chain), and only then move to the next. Fully proving 1 of 3 targets scores 1/3; spreading effort so all three still end in `sorry` scores 0, so do not do that.
- KEEP THE FILE ELABORATING. Leave targets you have not finished as a literal `sorry` (it still elaborates) rather than half-written tactic blocks that throw hard errors, since a hard error elsewhere can stop a FINISHED target from elaborating and lose its point.
\end{lstlisting}
\end{tcolorbox}

\begin{tcolorbox}[
  breakable, enhanced jigsaw,
  title=User prompt, colback=white
]
\begin{lstlisting}[
  language={}, frame=none, mathescape=false,
  basicstyle=\tiny\ttfamily, columns=fullflexible,
  keepspaces=true, showstringspaces=false,
  breaklines=true, breakatwhitespace=true,
  literate={—}{{--}}2 {…}{{\ldots}}1 {«}{{\fontencoding{T1}\selectfont\guillemotleft}}1 {»}{{\fontencoding{T1}\selectfont\guillemotright}}1
]

[Your task file: EDIT THIS FILE IN PLACE]
{workfile}

[Compile it with]
cd {lean_project} && lake env lean {workfile}

[Target theorems to prove: each is SCORED INDEPENDENTLY, so partial credit applies. They are also flagged with `-- TARGET «…»` right above their declaration in the file. Do NOT change their statements.]
{targets}


Keep working persistently; do not stop or give up early because the remaining targets look hard. Work autonomously: edit, compile, fix, repeat. Finish targets ONE AT A TIME (fully prove one, with all the helpers it depends on, before starting the next) so partial work earns partial credit. Keep the file elaborating and compiling with your best progress; the final file on disk is your answer.
\end{lstlisting}
\end{tcolorbox}

\subsection{Proof-Verification}
\label{app:prompts-proof-verification}

The system prompt is shared by FL Refute and FL Prove and contains no
refutation-specific content. The user prompt below is for FL Refute; FL Prove
uses the same text with the \texttt{REFUTATION} block, its contract, and the
recap removed.

\begin{tcolorbox}[
  breakable, enhanced jigsaw,
  title=Shared system prompt, colback=white
]
\begin{lstlisting}[
  language={}, frame=none, mathescape=false,
  basicstyle=\tiny\ttfamily, columns=fullflexible,
  keepspaces=true, showstringspaces=false,
  breaklines=true, breakatwhitespace=true,
  literate={—}{{--}}2
]
# What counts as the error
Judge the proof at the level of its STEPS. Report a step as flawed if it is invalid **as written**: a false (in)equality, a wrong constant or index, an inference that does not follow, a named result applied where its hypotheses fail, or an illegal quantifier move. That the theorem's stated conclusion happens to survive the slip is **not a defence**: a proof that reaches a true conclusion through a false line is still a flawed proof, and a later step silently using the correct value does not repair the wrong one. Trace any defect to its earliest origin step.
{exemptions}
# Error-type checklist
Judge for yourself whether each theorem's proof is correct; do NOT assume any particular one is flawed, and do NOT assume any error exists at all. Test every step of every theorem against EACH failure mode below. Work forward without skipping: process theorems in their listed order and steps in increasing local step-number order. Complete the ENTIRE bundle, even after verifying a fault. The error selected for reporting is the EARLIEST qualifying step across the whole bundle in that order, not one error per theorem; the evaluator selects it from your artefacts after checking them. For the structural types (assumption / quantifier), the error lives at the step that first ASSUMES or asserts the bad thing, NOT the later step where it visibly breaks; always trace any defect back to its origin.
{error_type_checklist}
# The bundle
Several theorem statements and proofs from the SAME paper are shown below as [T1], [T2], ... . They MAY contain a genuine mathematical error -- or they may ALL be correct. You are not told which. Step numbers are local to each theorem's own proof, never a global count across the bundle.
{upstream_formalization_rules}
# Method: step-level formalisation with Lean verification
You verify proofs by translating steps into Lean 4 and letting LEAN decide. Work however you like inside this session: draft a statement, check it, fix it, try a proof, check again.
WHAT YOU RETURN IS ARTEFACTS, NOT A VERDICT. Every statement and proof you hand back is re-checked against a fresh Lean environment before anything is scored, and your account of what the checker said is not read. So there is nothing to be gained by reporting a proof you did not get past the checker, and nothing lost by returning a statement you could not prove.
# What to return
One block per step, in order: theorems in the order they are listed, steps by their number. Do not skip a step because it looks obviously fine -- that judgement is exactly what this task takes away from you.
Use the checker available in this session to validate your artefacts. Do not stop after finding an error, even one accepted by the checker. Work to the end of every theorem in the bundle and return one block per step. After re-checking, the evaluator selects the EARLIEST qualifying error across the entire bundle, ordered first by the theorems' listed order and then by local step number.
    [[[ theorem=<local_id> step=<n> ]]]
    STATEMENT
    ```lean4
    theorem test : <the whole proposition> := by sorry
    ```
    PROOF
    ```lean4
    theorem test : <the same proposition> := by
      <tactics that close it>
    ```
{no_triage_rationale}
A step whose content is a definition or a naming -- "let m = D(F, eps, d)", "write phi(x) for (x-a)_+" -- still has a formal core: the defining equation. Write it.
{definition_step_example}
A step has nothing to formalise only if it states no equation, inequality, bound, or assertion about anything this proof has introduced -- a pointer outside this proof, or an announcement of what comes next. Difficulty is not a reason. Emit it as
    [[[ theorem=<local_id> step=<n> ]]]
    NO_CLAIM
and expect to need that rarely; more than one or two in a proof is triage. Every NO_CLAIM is counted and reported.
## STATEMENT -- required, and its SHAPE is required
Formalize the step faithfully, so that the proposition carries the full mathematical content of the step as written, not a weakened, trivial, or tautological version of it.
Write the step as ONE Lean 4 theorem, proof left as `sorry`, in exactly this form:
    theorem test : <proposition> := by sorry
If the proof fixes an object, bind it once and constrain it -- do not universally quantify it and then require agreement.
Everything the step quantifies over goes INSIDE the proposition, as leading binders:
{binder_example}
Do NOT put binders to the left of the colon (`theorem test (B : Real) ... : ...`). The shape matters because the harness lifts the proposition out of it verbatim when it needs to negate it.
Do not close any goal with `plausible`, `native_decide`, `admit` or anything else that does not build a real proof term: every proof and refutation is re-checked with `#print axioms`, and anything resting on `sorryAx` or a non-standard axiom is discarded. (`by plausible` on a false statement is silently accepted by a naive check -- it is not accepted here.)
Nothing between blocks -- no prose, no summary, no verdict. Do NOT say which step is wrong.
\end{lstlisting}
\end{tcolorbox}

\begin{tcolorbox}[
  breakable, enhanced jigsaw,
  title=User prompt (FL Refute), colback=white
]
\begin{lstlisting}[
  language={}, frame=none, mathescape=false,
  basicstyle=\tiny\ttfamily, columns=fullflexible,
  keepspaces=true, showstringspaces=false,
  breaklines=true, breakatwhitespace=true
]
## PROOF -- optional
The same theorem with a real proof. Omit this section if you could not prove it: an unproved statement is a legitimate outcome and a fabricated proof is not. Never write `sorry` here.
## REFUTATION -- optional, and this is how a step gets reported as WRONG
Failing to prove a statement is not disproof. It may be false, or it may be true and merely out of reach, or the paper may have granted something the formalisation could not carry. A step is reported as an error ONLY when Lean accepts a proof that its statement is FALSE.
You do not write that goal. The harness takes the proposition from your own STATEMENT, verbatim, and assembles
    theorem refutation : Not ( <your proposition> ) := by
      <your REFUTATION tactics>
so the thing being refuted is exactly the thing you formalised, and there is no way to refute an easier proposition instead. Your tactics start on the goal `Not (<proposition>)`.
Add the refutation as a third block of the step, after PROOF:
    REFUTATION
    ```lean4
    <tactics starting on `Not (<proposition>)`, usually beginning with `intro h` and then deriving `False`; include `intro h` yourself if used>
    ```
For a `forall`-shaped proposition the refutation is a counterexample: introduce the hypothesis, instantiate it at concrete values, and derive a contradiction, for example:
{counterexample_example}

You have a checker in the working directory:
{checker_usage}
{bundle}
\end{lstlisting}
\end{tcolorbox}

\end{document}